%% file: main.tex
\documentclass[letterpaper,journal,10pt]{IEEEtran}

\usepackage[T1]{fontenc}
\usepackage[utf8]{inputenc}
\usepackage{microtype}
\usepackage{graphicx}
\graphicspath{{figures/}}
\usepackage{booktabs}
\usepackage{array}
\usepackage{bm}
\usepackage{amsmath,amsthm,amsfonts,amssymb,mathtools}
\usepackage{algorithm}
\usepackage{algorithmic}
\makeatletter
\renewcommand{\fst@algorithm}{%
  \fs@ruled
  \def\@fs@pre{\@IEEEfiguretopskipspace\hrule height.8pt depth0pt\kern2pt}%
}
\makeatother
\usepackage{enumitem}
\usepackage{xcolor}
\usepackage{cite}
\usepackage{hyperref}
\hypersetup{
    pdftitle={Federated Optimization over Asymmetric Links via Bandwidth-Aware Randomized Direction Assignment},
    pdfauthor={Yifan Ji, Yuxuan Zhang, Xiaolu Wang, Puyu Cai, and Jun Zhang},
    colorlinks=true,
    linkcolor=black,
    citecolor=black,
    urlcolor=blue,
    hypertexnames=false
}
\usepackage[capitalize,noabbrev]{cleveref}
\newtheorem{assumption}{Assumption}
\newtheorem{lemma}{Lemma}
\newtheorem{proposition}{Proposition}
\newtheorem{theorem}{Theorem}
\newtheorem{corollary}{Corollary}
\newtheorem{remark}{Remark}
\crefname{assumption}{Assumption}{Assumptions}
\Crefname{assumption}{Assumption}{Assumptions}
\crefname{algorithm}{Algorithm}{Algorithms}
\Crefname{algorithm}{Algorithm}{Algorithms}

\DeclareRobustCommand{\algname}{\texorpdfstring{\ifmmode\text{\normalfont\ttfamily FedRaDA}\else\textnormal{\texttt{FedRaDA}}\fi}{FedRaDA}}
\DeclareRobustCommand{\synfl}{\texorpdfstring{\ifmmode\text{\normalfont\ttfamily SynFL}\else\textnormal{\texttt{SynFL}}\fi}{SynFL}}

\newcommand{\algorithmicinput}{\textbf{Input:}}
\newcommand{\INPUT}{\item[\algorithmicinput]}

\title{\fontsize{18}{22}\selectfont Federated Optimization over Asymmetric Links\\ via Bandwidth-Aware Randomized Direction Assignment}

\author{Yifan~Ji,
    Yuxuan~Zhang,
    Xiaolu~Wang,
    Puyu~Cai,
    and~Jun~Zhang%
    \thanks{Y. Ji, Y. Zhang, and X. Wang are with the MOE Engineering Research Center of Software/Hardware Co-Design and Application, East China Normal University, Shanghai 200062, China (e-mail: 71285902042@stu.ecnu.edu.cn; blackdot343@gmail.com; xiaoluwang@sei.ecnu.edu.cn).}%
    \thanks{P. Cai is with Bison Byte LLC, New York, NY 10004, United States (e-mail: pc3128@nyu.edu).}%
    \thanks{J. Zhang is with the Department of Electronic and Computer Engineering, The Hong Kong University of Science and Technology, Hong Kong SAR, China (e-mail: eejzhang@ust.hk).}%
    \thanks{(Corresponding author: Xiaolu Wang.)}%
}

\IEEEaftertitletext{\vspace{-2\baselineskip}}

\begin{document}

\maketitle

\begin{abstract}
    Synchronous federated learning (FL) over asymmetric links incurs both the cost of broadcasting high-dimensional models and the delay of collecting updates over heterogeneous uplinks. We propose Federated Learning via Randomized Direction Assignment ({\algname}), which addresses these challenges by jointly designing local optimization and communication around one shared low-dimensional update. Specifically, each client performs multiple local steps only on its assigned block of a common $r$-dimensional random subspace. Quota-controlled randomized assignment matches upload loads to bandwidth-based targets, while importance weighting corrects unequal assignment probabilities at the common round-start point. The server assembles the complementary blocks, and seeded reconstruction limits the shared broadcast and aggregation upload to $r$ scalars, apart from initialization and seed overhead. We derive a lower bound on the combined downlink--uplink transmission-time speedup over full-update synchronous FL that holds for every assignment realization. It shows that reusing the assignment across local steps couples the importance weights with the gradient-evaluation points. We address this coupling using a frozen common-point estimator and bounds on trajectory drift and martingale noise. Without assuming independent direction assignments, we establish an $\mathcal{O}(\sqrt{d/(rT)})$ stationarity rate for smooth nonconvex objectives under non-IID data, where $d$ is the model dimension and $T$ is the number of rounds. Experiments on OPT-1.3B fine-tuning show that {\algname} reaches target accuracy on SST-2 and BoolQ with substantially less simulated transmission time than the evaluated baselines.
\end{abstract}


\section{Introduction}\label{sec:intro}

\IEEEPARstart{F}{ederated} learning (FL) enables many clients to train a shared model while retaining raw data locally \cite{kairouz2021advances,mcmahan2017communication}.
This paradigm is particularly relevant to edge networks, where data are generated across smartphones and sensing devices with limited communication resources \cite{lim2020federated_mobile_edge}.

Its practical efficiency depends on coordinating learning across devices with unequal data distributions and communication capabilities.

Such deployments exhibit both statistical and system heterogeneity \cite{li2020federated}.
Client data are typically not independent and identically distributed (non-IID), so local objectives can differ substantially; meanwhile, device resources and network conditions determine how quickly clients can contribute updates.
Clients with faster links need not be statistically representative of the overall client population.
Communication efficiency must therefore be considered together with the global learning objective.
Accordingly, we consider the standard optimization formulation for FL with $n$ clients and a global model $\bm{x}\in\mathbb{R}^d$:
\begin{equation}
    \label{eq:fl_obj}
    \min_{\bm{x}\in\mathbb{R}^d} f(\bm{x})
    \coloneqq
    \frac{1}{n} \sum_{i=1}^{n} f_i(\bm{x}),
    \quad
    f_i(\bm{x})=\mathbb{E}_{\bm{\xi}\sim \mathbb{P}_i}[F_i(\bm{x};\bm{\xi})],
\end{equation}
where $f_i(\bm{x})$ is the local objective at client $i$, $\mathbb{P}_i$ is its local data distribution, and $d$ is the number of trainable parameters.

Implementing this objective requires repeated coordination between learning and communication.
In conventional synchronous FL, the server distributes the global model, clients perform local updates, and the server collects their results for aggregation.
A full-update round therefore involves a $d$-dimensional downlink broadcast and a separate $d$-dimensional upload from each participating client.
These exchanges recur throughout training, creating latency and energy costs on mobile devices \cite{zhu2020broadband,luo2021cost_effective}.
Although communication can be amortized over multiple local steps~\cite{wang2025communication}, the cost of each exchange still depends on both update size and link rates.
Consequently, reducing the number of rounds alone does not necessarily shorten training time, motivating joint consideration of learning progress and communication resources \cite{chen2021convergence_time,luo2024adaptive_sampling}.

\emph{Link asymmetry} makes this interaction particularly important in edge networks.
The downlink can carry common model information in a shared broadcast, whereas clients return distinct updates through separate uplinks.
Terminal power limits and unequal radio resources can make uplink capacity substantially lower than downlink capacity, as documented in cellular and LTE studies \cite{ghosh2007uplink_downlink_imbalance,rezaei2011lte_phy}.
Yet the downlink remains finite, so broadcasting a high-dimensional model can also be costly.
In addition, uplink rates vary across clients with channel quality, allocated resources, and device/network conditions.

Under synchronous coordination, the server must wait for the required client uploads before completing aggregation.
With parallel uploads, the slowest required transfer determines the duration of the uplink phase \cite{choi2023uplink_time}.
When clients return similarly sized updates, a slow link can therefore delay the round while faster clients have already finished transmitting.
We focus on this communication-limited setting and study how the model-exchange protocol and learning algorithm can jointly accommodate asymmetric and heterogeneous links.

\subsection{Motivation and Our Contributions}
These observations expose two coupled limitations of conventional synchronous FL: the cost of broadcasting a high-dimensional model and the mismatch between comparably sized client updates and unequal uplink capacities.
This leads to our central question:

\par\smallskip
\begingroup
    \setlength{\fboxsep}{5pt}
    \setlength{\fboxrule}{0.4pt}
    \noindent\fbox{%
        \parbox{\dimexpr\linewidth-2\fboxsep-2\fboxrule\relax}{%
            \emph{Are the communication bottlenecks arising from uplink--downlink asymmetry and client bandwidth heterogeneity inherent to synchronous FL, or can they be alleviated by jointly designing the optimization algorithm and the communication protocol?}%
        }%
    }\par
\endgroup
\smallskip

To answer this question, we propose \textbf{Fed}erated Optimization via \textbf{Ra}ndomized \textbf{D}irection \textbf{A}ssignment ({\algname}).
Our main contributions are summarized as follows:
\begin{enumerate}[label=$\bullet$, leftmargin=10pt, topsep=0pt]
    \item \textbf{Bandwidth-aware local coordinate updates.} We develop a new distributed optimization mechanism that assigns disjoint coordinate blocks of a shared subspace to clients according to their uplink bandwidths. Each client performs multiple local steps only on its assigned coordinates, and the server assembles the uploaded blocks into one shared update. Combining \emph{dependent quota rounding}, \emph{random permutation}, and \emph{importance-weighted local steps} keeps each client's upload load within one direction of its bandwidth-based target and yields an unbiased global projected-gradient estimator at the common round-start point. With seeded reconstruction, each round requires a shared broadcast of $r$ model-update scalars plus seeds, while clients upload exactly $r$ model-update scalars in total, independently of the number of clients and local steps.

    \item \textbf{Pathwise transmission-time guarantees.} We establish a pathwise lower bound on the combined downlink--uplink transmission-time speedup over full-update synchronous FL. By controlling the integer-rounding cost relative to the optimal continuous bandwidth allocation, the bound holds for \emph{every} realized quota assignment and reveals the \emph{communication speedup} from subspace compression and aggregate uplink capacity, with explicit dependence on link asymmetry and rounding overhead.

    \item \textbf{Convergence under assignment--trajectory coupling.} Reusing a bandwidth-aware coordinate assignment over multiple local steps couples the importance weights with the gradient-evaluation points, \emph{preventing} a direct extension of round-start unbiasedness. Quota constraints also introduce \emph{statistical dependence} across direction assignments. We address these challenges through a frozen unbiased estimator at the common global point and a decomposition of the multi-step update into frozen descent, assignment-induced trajectory drift, and martingale noise. Bounding these terms \emph{without} assuming independent direction assignments yields an $\mathcal{O}(\sqrt{d/(rT)})$ stationarity rate for smooth nonconvex objectives under non-IID data, with explicit dependence on the assignment distribution and data heterogeneity.

    \item \textbf{Empirical transmission-time gains.} Experiments on federated fine-tuning of the OPT-1.3B language model across three simulated link scenarios show that {\algname} achieves $3.0$--$7.3\times$ and $1.6$--$4.5\times$ speedups in simulated transmission time to the prescribed accuracy targets on SST-2 and BoolQ, respectively, over the strongest evaluated baseline in each scenario. Ablations separate the effects of subspace compression and bandwidth-aware assignment, including a near-homogeneous, near-symmetric control.
\end{enumerate}

\subsection{Related Work}\label{sec:related_work}

\subsubsection*{Compression-based methods}
Compression-based methods reduce the number of transmitted bits by encoding gradients or model updates through quantization, sparsification, or sketching~\cite{shlezinger2021uveqfed}.
QSGD~\cite{alistarh2017qsgd} stochastically quantizes gradients at adjustable precision, whereas TernGrad~\cite{wen2017terngrad} maps each data-parallel worker's gradient coordinates to scaled ternary values before parameter-server aggregation.
Sparsified SGD~\cite{stich2018sparsified} transmits only selected coordinates, error-feedback methods~\cite{karimireddy2019error} compensate for accumulated compression errors, and FetchSGD~\cite{rothchild2020fetchsgd} aggregates mergeable client sketches with server-side momentum and error accumulation.
SignSGD~\cite{bernstein2019signsgd} communicates gradient signs; DIANA~\cite{mishchenko2019distributed} compresses gradient differences; MARINA~\cite{gorbunov2021marina} combines compressed differences with probabilistic full-gradient refreshes; and FedPAQ~\cite{reisizadeh2020fedpaq} combines quantized client updates with periodic averaging in FL.
These methods reduce the size of each client message, but retain one separate message per participating client; a synchronous server must still collect these messages over individual uplinks before completing the round.
In contrast, {\algname} distributes the coordinates of one shared subspace update across clients and enforces an aggregate uplink budget of exactly $r$ scalars per round, rather than compressing $n$ distinct client updates.

\subsubsection*{Subspace and submodel methods}
In centralized optimization, stochastic subspace descent projects an update onto a freshly sampled low-dimensional subspace at each iteration, reducing the number of directional coordinates needed in high dimensions~\cite{kozak2021stochastic}.
Random-projection personalized FL~\cite{han2024random} and low-loss-subspace personalized FL~\cite{hahn2022connecting} use lower-dimensional representations to reduce or restructure federated optimization.
The heterogeneous-data subspace method FedSub~\cite{zhang2025efficient} constrains local updates to low-dimensional subspaces, FedKRSO~\cite{yang2026fedkrso} performs federated full fine-tuning of LLMs within shared random subspaces, and regulated subspace projection~\cite{park2023regulated} compresses local model updates.
Submodel methods take a different route: each client trains and communicates only a smaller active subnetwork of the global model, reducing both local computation and the number of transmitted parameters.
Federated Dropout~\cite{caldas2018expanding} samples a reduced local model, HeteroFL~\cite{diao2021heterofl} assigns capacity-adaptive subnetworks to heterogeneous clients, and the class-aware submodel method~\cite{campana2024fedsub} extracts and fuses class-specific subnetworks for personalized FL.
In federated LoRA fine-tuning, FFA-LoRA~\cite{sun2024improving} freezes the randomly initialized $\bm A$ matrices and trains only $\bm B$, which also halves the per-client payload.
These methods generally reduce the dimension of each client's update while retaining a separate projected or submodel update from each client.
The key distinction of {\algname} is to partition the optimization of one shared subspace update across clients: each client takes multiple local steps only on its assigned coordinate block, with larger target quotas for faster uplinks.
The server assembles these complementary blocks, keeping the aggregate upload at exactly $r$ scalars.
Unlike centralized subspace descent, each direction is optimized using only its assigned client's data; randomized direction--client pairing and importance weighting recover the global projected gradient in expectation at the common round-start point under non-IID data.
The assignment thus shapes both the local optimization trajectories and the communication loads.

\subsubsection*{Asynchronous methods}
Asynchronous FL removes the round-wide barrier: the server can apply a client update upon arrival, as in FedAsync~\cite{xie2019asynchronous}, or aggregate a small buffer of arriving updates, as in FedBuff~\cite{nguyen2022fedbuff}.
Semi-asynchronous methods coordinate subsets of clients rather than the entire population: SAFA~\cite{wu2021safa} and FedSA~\cite{ma2021fedsa} use partial synchronization, FedAT~\cite{chai2021fedat} organizes clients into asynchronous tiers, and FedCompass~\cite{li2024fedcompass} schedules local workloads according to client computing speeds.
These designs are attractive under heterogeneous computation and network delays because fast clients need not remain idle while waiting for the slowest participant, and the server can use completed work sooner.
Recent work establishes linear speedup for asynchronous FL with heterogeneous clients~\cite{wang2025linear}, develops momentum-driven adaptive asynchronous FL~\cite{yan2025momentum}, and uses a delayed aggregation mechanism in DuDe-SGD~\cite{wang2026tackling} to handle arbitrary objective heterogeneity without worker scheduling.
This flexibility comes at the cost of \emph{staleness}: updates computed from older global models may no longer align with the descent direction at the server's current model.
The resulting stale-model error can slow convergence and necessitate staleness-aware weighting or delay constraints~\cite{xie2019asynchronous,nguyen2022fedbuff}.
Under non-IID data, this error interacts with differences among local objectives and can be compounded by unequal client participation.
These limitations motivate alleviating communication bottlenecks while preserving synchronous coordination.
{\algname} starts all clients from the same global model each round and adapts their assigned subspace coordinates to link capacities, reducing the per-round transmission load without introducing cross-round staleness.

\section{The {\algname} Algorithm}\label{sec:algodev}

We consider the objective~\eqref{eq:fl_obj} with $n$ clients at each round $t=0,1,\dots,T-1$.
We assume a synchronous system: all clients start each round from the same global model $\bm{x}^t$ and complete their computations and uplink transmissions within the round.

At round $t$, the server uses a public random seed $\mathcal{S}_t$ to generate an orthonormal subspace basis
\(
    \bm{U}^t = [\bm{u}^t_1,\dots,\bm{u}^t_r] \in \mathbb{R}^{d\times r},
\)
where $\bm{U}^{t\top}\bm{U}^t=\bm{I}_r$, and broadcasts the seed so that every client can reconstruct the same basis.
At each local step, client $i$ draws a fresh sample or mini-batch $\bm{\xi}$ and computes $\nabla F_i(\bm{x};\bm{\xi})$ at its current local model $\bm{x}$.
For each assigned direction $\bm{u}_k^t$, it evaluates the scalar inner product $\bm{u}_k^{t\top}\nabla F_i(\bm{x};\bm{\xi})$ and uses it to update the corresponding subspace coordinate; the full stochastic gradient remains local and is never transmitted.
Because $\nabla f(\bm{x}^t)=\frac{1}{n} \sum_{i=1}^n \nabla f_i(\bm{x}^t)$, the ideal global coordinate vector is $\bm{w}^t \coloneqq \bm{U}^{t\top}\nabla f(\bm{x}^t)\in\mathbb{R}^r$, whose $k$-th entry is
\begin{equation*}
    (\bm{w}^t)_k
    = \bm{u}^{t\top}_k \nabla f(\bm{x}^t)
    = \frac{1}{n}\sum_{i=1}^n \bm{u}^{t\top}_k \nabla f_i(\bm{x}^t).
\end{equation*}
Lifting $\bm{w}^t$ back to the parameter space gives $\bm{U}^t\bm{w}^t=\bm{U}^t\bm{U}^{t\top}\nabla f(\bm{x}^t)$; hence, the federated task in each round is to estimate $\bm{w}^t$ without uploading full gradients.

\subsection{Quota-Controlled Randomized Assignment}
To reduce uplink communication time, we do \emph{not} ask every client to form and upload all $r$ projected-gradient coordinates.
Instead, we assign each direction to exactly one client using a \emph{quota-controlled randomized assignment} rule.
The rule is designed for a target assignment distribution
\(
    q_i>0,\ \sum_{i=1}^n q_i=1,
\)
where $\bm{q}$ is a design parameter that can reflect uplink bandwidth heterogeneity (larger $q_i$ for clients with stronger uplink).
At each round, the assignment seed is sampled independently of the round-start history and the subspace seed.

The assignment has two stages.
First, the server converts the \emph{fractional} target loads $\alpha_i \coloneqq rq_i$ ($i=1,\dots,n$) into \emph{integer} quotas.
Write $a_i\coloneqq \lfloor \alpha_i\rfloor$, $\rho_i\coloneqq \alpha_i-a_i$, and $R\coloneqq r-\sum_{i=1}^n a_i=\sum_{i=1}^n \rho_i$.
Since $\sum_i\alpha_i=r$, the number $R$ is an integer.
We employ the \emph{dependent rounding} \cite{gandhi2006dependent}, in which the server samples binary variables $Z_i^t\in\{0,1\}$ such that $\sum_{i=1}^n Z_i^t=R$ and $\mathbb{E}[Z_i^t]=\rho_i$ and sets $M_i^t\coloneqq a_i+Z_i^t$.
Thus, the realized quotas satisfy
\begin{equation}\label{eq:quota-sum}
    \sum_{i=1}^n M_i^t=r,\quad
    \mathbb{E}[M_i^t]=rq_i,\quad
    M_i^t\in\{\lfloor rq_i\rfloor,\lceil rq_i\rceil\}.
\end{equation}
Second, the server forms a \emph{multiset} containing $M_i^t$ copies of client label $i$ for each client $i$, uniformly randomly permutes this multiset, and assigns the $k$-th permuted label to direction $k$.

Equivalently, the permuted label sequence defines a random assignment map $\tau_t:\{1,\dots,r\}\to \{1,\dots,n\}$, where $\tau_t(k)$ is the client assigned to direction $k$ at round $t$. Client $i$ then receives $\mathcal{K}_i^t=\{k:\tau_t(k)=i\}$ with $|\mathcal{K}_i^t|=M_i^t$. It is apparent that $\mathcal{K}_i^t \cap \mathcal{K}_j^t = \emptyset$ for all $i\neq j$ and $\bigcup_{i=1}^n \mathcal{K}_i^t=\{1,\dots,r\}$.
This construction has the marginal law required by the importance-weighted estimator, as formalized next.
\begin{lemma}[Marginal law of randomized direction assignment]
    \label{lem:quota_assignment_marginal_law}
    Suppose that the integer quotas satisfy \eqref{eq:quota-sum} and that the corresponding multiset of client labels is uniformly randomly permuted as described above. Then, for every client $i$ and direction index $k$, $\mathbb{P}\!\left(\tau_t(k)=i\mid M_1^t,\dots,M_n^t\right) = {M_i^t}/{r}$, and hence
    \begin{equation}
        \label{eq:conditional_marginal_quota_assignment}
        \begin{aligned}
            \mathbb{P}(\tau_t(k)=i) = \mathbb{E}[M_i^t/r]=q_i.
        \end{aligned}
    \end{equation}
\end{lemma}
The proof of \Cref{lem:quota_assignment_marginal_law} is given in Appendix~\ref{app:quota}.
The marginal law is essential when clients have non-IID data and hence different local gradients.
For a particular direction $\bm{u}_k^t$, the desired coordinate is the average of the corresponding local coordinates over all clients.
If direction $k$ were always assigned to client $i$, the server would instead receive only $\bm{u}_k^{t\top}\nabla f_i(\bm{x}^t)$, which generally differs from that global average.
Giving each client the appropriate total number of directions balances the communication load, but by itself does not average the client contributions to any individual coordinate.
We therefore reshuffle the direction--client pairing in every round.
Conditioning on $\bm{x}^t$ and $\bm{U}^t$, our randomized assignment selects client $i$ for direction $k$ with probability $q_i$, and the importance factor $1/(nq_i)$ then gives
\begin{equation*}
    \mathbb{E}_{\tau_t}\!\left[
    \frac{\bm{u}_k^{t\top}\nabla f_{\tau_t(k)}(\bm{x}^t)}{nq_{\tau_t(k)}}
    \right]
    =
    \frac{1}{n}\sum_{i=1}^n\bm{u}_k^{t\top}\nabla f_i(\bm{x}^t)
    =(\bm{w}^t)_k.
\end{equation*}
Thus, conditional on the sampled subspace, the importance-weighted coordinate is an unbiased estimate of its global counterpart at the common round-start point.
The assignments across different direction indices are generally \emph{dependent} because the quotas are controlled, but the analysis below only requires the marginal law $\mathbb{P}(\tau_t(k)=i)=q_i$ and does not rely on independence across coordinates.

\begin{remark}[Why quota-controlled assignment rather than independent assignment?]
    A naive alternative assigns directions independently according to $\bm q$. Although it has the same marginal law \eqref{eq:conditional_marginal_quota_assignment}, its realized client loads can deviate substantially from their targets: client $i$ receives no direction with probability $(1-q_i)^r$, while another client may receive all $r$ directions and become a random straggler. In contrast, the quota-controlled rule enforces $M_i^t\in\{\lfloor rq_i\rfloor,\lceil rq_i\rceil\}$ in every realization, limiting each client's deviation from its target to less than one direction and enabling the \emph{pathwise} transmission-time guarantee later established in \Cref{thm:per_round_comm_speedup}.
\end{remark}

\subsection{Local Updates}
Multiple local updates are a standard mechanism in FL for amortizing communication over several optimization steps \cite{mcmahan2017communication,li2020federated,karimireddy2020scaffold}.
Here, however, evolving and uploading the full $d$-dimensional local-model difference used in typical FL would destroy the communication advantage of directional updates.
Accordingly, {\algname} keeps every local iterate inside a shared subspace, updates only the coordinate block assigned to each client, and communicates only the resulting scalar coordinates.

In particular, throughout round $t$, our method restricts all local updates to the affine subspace
\begin{equation}
    \label{eq:Lt_def}
    \mathcal{L}_t
    \;\coloneqq\;
    \big\{\bm{x}^t+\bm{U}^t\bm{z}:\ \bm{z}\in\mathbb{R}^r\big\},
\end{equation}
where $\bm{x}^t$ is the global model at the beginning of round $t$.
To make the subsequent local analysis transparent, we reparameterize each local objective $f_i(\bm{x})$
over $\mathcal{L}_t$ via the low-dimensional coordinate $\bm{z}\in\mathbb{R}^r$:
\[
    \phi_i^t(\bm{z}) \coloneqq f_i(\bm{x}^t+\bm{U}^t\bm{z}).
\]
This auxiliary function does not change the optimization problem; it merely expresses the restriction
of $f_i$ to the affine space $\mathcal{L}_t$ using the coordinate $\bm{z}$.
By the chain rule, the $k$-th partial derivative reads
\[
    \frac{\partial \phi_i^t(\bm{z})}{\partial z_k}
    =\bm{u}_k^{t\top}\nabla f_i(\bm{x}^t+\bm{U}^t\bm{z}).
\]
Thus, taking the inner product of the local gradient with $\bm{u}_k^t$ gives the $k$-th coordinate partial derivative of the low-dimensional function $\phi_i^t$.
At inner step $\ell$, client $i$ draws one fresh local sample or mini-batch $\bm{\xi}_i^{t,\ell} \sim \mathbb{P}_i$, computes
\[
    \widetilde{\bm{g}}_i^{t,\ell}\coloneqq
    \nabla F_i(\bm{x}^t+\bm{U}^t\bm{z}_i^{t,\ell};\bm{\xi}_i^{t,\ell}),
\]
and uses it for all assigned directions.
The resulting stochastic projected-gradient coordinate is
\[
    \widetilde{w}_{i,k}^{t,\ell}
    \coloneqq
    \bm{u}_k^{t\top}\widetilde{\bm{g}}_i^{t,\ell},
\]
which serves as an estimator of $\partial \phi_i^t(\bm{z}_i^{t,\ell})/\partial z_k$.

Under disjoint direction assignment, coordinate $k$ is updated \emph{only} by client $\tau_t(k)$.
Let $\bm{z}_i^{t,\ell}\in\mathbb{R}^r$ denote client $i$'s local coordinate after $\ell$ inner steps,
with $z_{i,k}^{t,\ell}=0$ for every unassigned coordinate $k\notin\mathcal{K}_i^t$,
and define its local model $\bm{x}_i^{t,\ell} \coloneqq \bm{x}^t+\bm{U}^t\bm{z}_i^{t,\ell}$ with $\bm{z}_i^{t,0}=\bm{0}$.
For any assigned coordinate $k\in\mathcal{K}_i^t$, the client performs $L$ local inner steps of the form
\begin{equation}
    \label{eq:inner_scalar_update}
    z_{i,k}^{t,\ell+1}
    =z_{i,k}^{t,\ell}
    -\frac{\gamma}{nq_i}\widetilde{w}_{i,k}^{t,\ell},
    \quad k\in\mathcal{K}_i^t,\quad 0\le\ell<L,
\end{equation}
where $\gamma > 0$ is the local stepsize.
Subtracting $z_{i,k}^{t,\ell}$ from both sides of \eqref{eq:inner_scalar_update} and summing over $\ell=0,\dots,L-1$ yields the telescoping identity
\(
    z_{i,k}^{t,L}-z_{i,k}^{t,0} = -\frac{\gamma}{nq_i} \sum_{\ell=0}^{L-1}\widetilde{w}_{i,k}^{t,\ell}.
\)
Since every local coordinate is initialized at zero, client $i$ therefore uploads, for each $k\in\mathcal K_i^t$,
\begin{equation}
    z_{i,k}^{t,L}
    = -\frac{\gamma}{nq_i}
    \sum_{\ell=0}^{L-1}\widetilde{w}_{i,k}^{t,\ell}.
    \label{eq:local_coordinate_closed_form}
\end{equation}

\subsection{Global Recursion}
At the end of the local loop, the server receives $z_{i,k}^{t,L}$ from client $i$ for every $k\in\mathcal K_i^t$.
Recall that all unassigned entries of $\bm z_i^{t,L}$ are zero.
Because the assignment sets form a disjoint partition of $\{1,\dots,r\}$, the server can concatenate the uploaded coordinate blocks into a single subspace displacement by
\begin{equation*}
    \bm\delta^t
    \coloneqq
    \eta\sum_{i=1}^n\bm z_i^{t,L}.
\end{equation*}
This sum does not average multiple client values for the same coordinate: coordinate $k$ has exactly one potentially nonzero contributor, namely client $\tau_t(k)$.
Consequently,
\(
    \delta_k^t=\eta z_{\tau_t(k),k}^{t,L}\text{ for }k=1,\dots,r,
\)
where $\eta >0$ is the global stepsize.
It then lifts this coordinate vector through the common basis:
\begin{equation*}
    \bm{x}^{t+1}
    =\bm{x}^t+\bm{U}^t\bm{\delta}^t
    =\bm{x}^t+\sum_{k=1}^r\delta_k^t\bm{u}_k^t.
\end{equation*}
Finally, substituting \eqref{eq:local_coordinate_closed_form} with $i=\tau_t(k)$ into this server update gives the global recursion
\begin{equation*}
    \bm{x}^{t+1} =\bm{x}^t-\eta\gamma \sum_{k=1}^r \frac{1}{nq_{\tau_t(k)}} \bm{u}_k^t \sum_{\ell=0}^{L-1} \widetilde{w}_{\tau_t(k),k}^{t,\ell}.
\end{equation*}

\begin{remark}[Equivalence between iterations in the parameter space and the coordinate space]
    Any iterate $\bm{x}\in\mathcal{L}_t$ can be written uniquely as $\bm{x}=\bm{x}^t+\bm{U}^t\bm{z}$ with $\bm{z}=\bm{U}^{t\top}(\bm{x}-\bm{x}^t)$.
    Hence, an update in the original space stays inside $\mathcal{L}_t$ if and only if it can be written as
    \begin{equation}
        \label{eq:x_update_subspace_form}
        \bm{x}^{t,\ell+1}
        =
        \bm{x}^{t,\ell}+\bm{U}^t\Delta\bm{z}
        \qquad \text{for some } \Delta\bm{z}\in\mathbb{R}^r.
    \end{equation}
    In that case, defining $\bm{x}^{t,\ell}=\bm{x}^t+\bm{U}^t\bm{z}^{t,\ell}$ yields the coordinate recursion
    \begin{equation}
        \label{eq:z_update_equiv}
        \bm{z}^{t,\ell+1}
        =
        \bm{z}^{t,\ell}+\Delta\bm{z}.
    \end{equation}
    Conversely, any coordinate update \eqref{eq:z_update_equiv} induces the parameter-space update \eqref{eq:x_update_subspace_form} via $\bm{z}^{t,\ell} = \bm{U}^{t\top}(\bm{x}^{t,\ell}-\bm{x}^t)$.
    Therefore, as long as the algorithm restricts updates to $\mathcal{L}_t$, the original-space iterates $\{\bm{x}^{t,\ell}\}$ and the coordinate iterates $\{\bm{z}^{t,\ell}\}$ are in one-to-one correspondence.
\end{remark}

\emph{Algorithmic intuition.}
The central idea is to separate how many coordinates a client handles from its statistical weight in the global objective.
Bandwidth-aware quotas let faster clients handle more coordinates in expectation, while random direction--client pairing and inverse-probability weighting keep the round-start projected-gradient estimate unbiased for the equally weighted objective.
Within a round, clients refine complementary pieces of one shared update and upload only their final coordinates; the server assembles these pieces without collecting multiple values for the same coordinate.
Additional local steps therefore deepen local optimization without enlarging the upload payload.
Reusing the assignment makes this accumulation possible, but also couples the local trajectories to the assignment; the convergence analysis controls the resulting drift.
The complete procedure is summarized in \Cref{alg:fedrada_local}.
The seeded basis routines used in the algorithm are detailed next.

\begin{algorithm}[t]
    \caption{{\algname}}
    \label{alg:fedrada_local}
    \small
    \begin{algorithmic}[1]
        \INPUT Subspace dimension $r \le d$, rounds $T$, local steps $L$, global and local stepsizes $\eta, \gamma>0$, assignment distribution $\bm{q}$
        \REQUIRE $\textsc{Assign}(\mathcal{A}_t,r,\bm{q})$ applies dependent quota rounding followed by a uniform multiset permutation
        \REQUIRE $\textsc{Column}(\mathcal{S},k,d)$ returns the direction $\bm{u}_k$ on demand
        \REQUIRE $\textsc{Apply}(\mathcal{S},\bm{\delta},d,r)$ computes $\bm{U}\bm{\delta}$ without materializing $\bm{U}$
        \STATE Initialize $\bm{x}^0\in\mathbb{R}^d$ and broadcast $\bm{x}^0$
        \FOR{$t=0,1,\dots,T-1$}
            \STATE Server samples seeds $\mathcal{S}_t$ and $\mathcal{A}_t$, then broadcasts $(\mathcal{S}_t,\mathcal{A}_t)$
            \STATE All parties reconstruct $\tau_t(1:r)\gets\textsc{Assign}(\mathcal{A}_t,r,\bm{q})$
            \FOR{each client $i=1,\dots,n$ \textbf{in parallel}}
                \STATE Set $\mathcal{K}_i^t\gets\{k:\tau_t(k)=i\}$
                \STATE Initialize $z_{i,k}^{t,0}\gets0$ for every $k\in\mathcal{K}_i^t$
                \FOR{$\ell=0,1,\dots,L-1$}
                    \STATE Draw a fresh local sample or mini-batch $\bm{\xi}_i^{t,\ell}\sim\mathbb{P}_i$
                    \STATE $\bm{x}_i^{t,\ell}\gets\bm{x}^t+\sum_{k\in\mathcal{K}_i^t}z_{i,k}^{t,\ell}\textsc{Column}(\mathcal{S}_t,k,d)$
                    \STATE $\widetilde{\bm{g}}_i^{t,\ell}\gets\nabla F_i(\bm{x}_i^{t,\ell};\bm{\xi}_i^{t,\ell})$
                    \FOR{each $k\in\mathcal{K}_i^t$}
                        \STATE Set $\bm{u}_k^t\gets\textsc{Column}(\mathcal{S}_t,k,d)$
                        \STATE $\widetilde{w}_{i,k}^{t,\ell}\gets\bm{u}_k^{t\top}\widetilde{\bm{g}}_i^{t,\ell}$
                        \STATE $z_{i,k}^{t,\ell+1}\gets z_{i,k}^{t,\ell}-(\gamma/nq_i)\widetilde{w}_{i,k}^{t,\ell}$
                    \ENDFOR
                    \STATE No coordinates outside $\mathcal{K}_i^t$ are materialized
                \ENDFOR
                \STATE Client uploads the ordered scalars $\{z_{i,k}^{t,L}:k\in\mathcal{K}_i^t\}$ to the server
            \ENDFOR
            \FOR{$k=1,\dots,r$}
                \STATE Server sets $i\gets\tau_t(k)$ and $\delta_k^t\gets\eta z_{i,k}^{t,L}$
            \ENDFOR
            \STATE Server updates $\bm{x}^{t+1}\gets\bm{x}^t+\textsc{Apply}(\mathcal{S}_t,\bm{\delta}^t,d,r)$
            \STATE Server broadcasts $\bm{\delta}^t$
            \STATE All clients reconstruct $\bm{x}^{t+1}\gets\bm{x}^t+\textsc{Apply}(\mathcal{S}_t,\bm{\delta}^t,d,r)$
        \ENDFOR
    \end{algorithmic}
\end{algorithm}

\subsection{Seeded Subspace Implementation}\label{subsec:seeded_subspace_implementation}

The server and clients must use the same subspace, but explicitly transmitting and storing its $d\times r$ basis would introduce substantial overhead.
We therefore describe a seeded implementation that avoids these costs while satisfying the orthonormality and isotropy conditions used in the analysis.

\Cref{alg:fedrada_local} only requires a seeded basis interface with two routines: \textsc{Column}$(\mathcal{S}_t,k,d)$, which returns the $k$-th direction $\bm{u}_k^t$, and \textsc{Apply}$(\mathcal{S}_t,\bm{\delta}^t,d,r)$, which computes $\bm{U}^t\bm{\delta}^t=\sum_{k=1}^r\delta_k^t\bm{u}_k^t$.
A memory-efficient implementation can realize these two routines through a seed-defined structured orthogonal transform, following the standard subsampled randomized Hadamard transform construction used in randomized numerical linear algebra \cite{ailon2006approximate,tropp2011improved}.

Specifically, let
\(
    \bm{U}^t=\bm{D}_t\bm{H}\bm{E}_{J_t},
\)
where $\bm{H}\in\mathbb{R}^{d\times d}$ is a fixed orthogonal transform such as a normalized Hadamard or DCT matrix, $\bm{D}_t=\mathrm{diag}(\epsilon_1^t,\dots,\epsilon_d^t)$ is a random sign diagonal matrix, and $\bm{E}_{J_t}\in\mathbb{R}^{d\times r}$ selects $r$ columns indexed by an ordered uniform sample without replacement $J_t=\{j_1,\dots,j_r\}\subset\{1,\dots,d\}$.
The seed $\mathcal{S}_t$ deterministically generates mutually independent random signs $\epsilon_a^t\in\{\pm1\}$ and column indices $J_t$ sampled independently of $\bm{D}_t$, so every device obtains the same implicit basis without storing $\bm{U}^t$.
The orthogonality and isotropy properties follow directly.
Since $J_t$ contains $r$ distinct indices, $\bm{E}_{J_t}^{\top}\bm{E}_{J_t}=\bm{I}_r$.
Together with $\bm{D}_t^{\top}\bm{D}_t=\bm{I}_d$ and $\bm{H}^{\top}\bm{H}=\bm{I}_d$, this gives
\[
    \bm{U}^{t\top}\bm{U}^t
    =
    \bm{E}_{J_t}^{\top}\bm{H}^{\top}\bm{D}_t^{\top}
    \bm{D}_t\bm{H}\bm{E}_{J_t}
    =
    \bm{E}_{J_t}^{\top}\bm{E}_{J_t}
    =
    \bm{I}_r .
\]
For isotropy, let $\mathcal F_t$ denote the $\sigma$-field generated by all algorithmic randomness revealed \emph{before} the round-$t$ subspace and assignment seeds are sampled.
The subspace seed $\mathcal S_t$ is sampled independently of $\mathcal F_t$.
Condition on $\mathcal F_t$ and $\bm{D}_t$ and use the uniform sampling of $J_t$.
Each coordinate is selected with probability $r/d$, so
\(
    \mathbb{E}_{J_t}[\bm{E}_{J_t}\bm{E}_{J_t}^{\top}]
    =
    (r/d)\bm{I}_d .
\)
Therefore,
\[
    \begin{aligned}
        &\mathbb{E}_{J_t}[\bm{U}^t\bm{U}^{t\top}\mid \mathcal F_t,\bm{D}_t]\\
        &=\bm{D}_t\bm{H}
        \mathbb{E}_{J_t}[\bm{E}_{J_t}\bm{E}_{J_t}^{\top}]
        \bm{H}^{\top}\bm{D}_t^{\top}
        =\frac{r}{d}\bm{I}_d,
    \end{aligned}
\]
and taking conditional expectation over $\bm{D}_t$ gives
\[
    \mathbb{E}[\bm{U}^t\bm{U}^{t\top}\mid\mathcal F_t]=(r/d)\bm{I}_d,
\]
matching the isotropy condition in \Cref{ass:isotropy_basic} below.

\textsc{Column}$(\mathcal{S}_t,k,d)$ regenerates the signs and the index $j_k$, then returns only the needed direction
\(
    \bm{u}_k^t=\bm{D}_t\bm{H}\bm{e}_{j_k}.
\)
\textsc{Apply}$(\mathcal{S}_t,\bm{\delta}^t,d,r)$ regenerates the same signs and indices, scatters $\delta_k^t$ to coordinate $j_k$ to form a sparse vector $\bm{s}\in\mathbb{R}^d$ with $s_{j_k}=\delta_k^t$, and returns $\bm{D}_t\bm{H}\bm{s}$.
Indeed, the following chain of equalities holds:
\[
    \begin{aligned}
        &\bm{D}_t\bm{H}\bm{s}
        = \bm{D}_t\bm{H}\bm{E}_{J_t}\bm{\delta}^t
        = \bm{D}_t\bm{H}
        \left(
        \sum_{k=1}^r \delta_k^t \bm{e}_{j_k}
        \right)
        \\
        &= \sum_{k=1}^r \delta_k^t \bm{D}_t\bm{H}\bm{e}_{j_k}
        = \sum_{k=1}^r \delta_k^t \bm{u}_k^t
        = \bm{U}^t \bm{\delta}^t.
    \end{aligned}
\]
Thus, \textsc{Column} costs $\mathcal{O}(d)$ time if a full direction vector is needed, while \textsc{Apply} costs $\mathcal{O}(d\log d)$ time and $\mathcal{O}(d)$ workspace for fast Hadamard/DCT-type transforms.

Together with the assignment seed, this implementation lets each client reconstruct $\bm{U}^t$ and $\mathcal{K}_i^t$ without transmitting coordinate metadata or storing the full basis.
Each client uploads only its assigned scalars and reconstructs the full broadcast update locally from $\bm{\delta}^t$.
Beyond the transform workspace, bookkeeping costs $\mathcal{O}(r+n)$ server and $\mathcal{O}(r+M_i^t)$ client memory.

\section{Theoretical Analyses}

\subsection{Round-Wise Transmission-Time Speedup}\label{subsec:comm_compare}

We compare the per-round transmission time of {\algname} with standard full-update synchronous FL, denoted by \texttt{SynFL}, over asymmetric and heterogeneous links.
We count only transmission time and ignore queueing and processing latency.
The communicated coordinate dimension is $r$ independently of $L$, whereas the additional local computation incurred as $L$ grows is outside this transmission-time model.

\emph{System model.}
Let $B$ be the number of transmitted bits per scalar.
For client $i$, let $b_i^{\downarrow}$ and $b_i^{\uparrow}$ denote its downlink and uplink rates.
Define $b_{\min}^{\downarrow}\coloneqq \min_i b_i^{\downarrow}$, $b_{\min}^{\uparrow}\coloneqq \min_i b_i^{\uparrow}$, and $b_{\rm sum}^{\uparrow}\coloneqq \sum_{j=1}^n b_j^{\uparrow}$.
Each synchronous round consists of one common downlink broadcast and parallel client uplinks.
In \texttt{SynFL}, the server broadcasts a $d$-dimensional model or increment and each client uploads a $d$-dimensional update.
In {\algname}, the server broadcasts $\bm{\delta}^t\in\mathbb{R}^r$ together with the subspace and assignment seeds, while client $i$ uploads its assigned $M_i^t$ scalar coordinates after the local loop.
Ignoring lower-order seed overhead, the downlink payload is reduced from $dB$ to $rB$ bits, and the quota constraint $\sum_i M_i^t=r$ makes the total uplink payload exactly $rB$ bits, independent of the number of clients.

Because the clients upload in parallel, the uplink-phase duration is determined by the longest client transmission.
This motivates assigning larger coordinate loads to clients with faster uplinks.
To derive an ideal bandwidth-aware allocation, we temporarily relax the integer quotas $M_i^t$ to fractional loads $\alpha_i\geq0$ satisfying $\sum_i\alpha_i=r$.
Under this relaxation, client $i$ requires $B\alpha_i/b_i^\uparrow$ seconds to upload its assigned load, so minimizing the uplink-phase duration leads to the \emph{continuous load balancing} problem
\begin{equation}
    \label{eq:continuous_uplink_load_balancing}
    \min_{\substack{\alpha_i\geq0,\ i=1,\ldots,n\\ \sum_{i=1}^n\alpha_i=r}}\;
    \max_{1\leq i\leq n}\;
    {B\alpha_i}/{b_i^\uparrow}.
\end{equation}

\begin{lemma}[Optimal bandwidth-aware fractional allocation]
    \label{lem:optimal_continuous_uplink_allocation}
    Assume $b_i^\uparrow>0$ for all $i$.
    The continuous load balancing problem \eqref{eq:continuous_uplink_load_balancing} has the unique minimizer
    \[
        \alpha_i^\star=r{b_i^\uparrow}/{b_{\rm sum}^\uparrow},
        \qquad i=1,\ldots,n,
    \]
    and optimal value $rB/b_{\rm sum}^\uparrow$.
    Equivalently, the optimal target assignment distribution for this continuous relaxation is
    \[
        q_i^\star=\alpha_i^\star/r=b_i^\uparrow/b_{\rm sum}^\uparrow
        \qquad i=1,\ldots,n.
    \]
\end{lemma}
The proof is given in Appendix~\ref{app:allocation}.
Although the optimizer in \Cref{lem:optimal_continuous_uplink_allocation} provides the ideal continuous benchmark, its fractional loads need not be integer feasible.
We therefore quantify the worst-case transmission-time overhead incurred when these loads are converted into integer quotas.
Define
\[
    \begin{aligned}
        \rho_i^\star \coloneqq
        \alpha_i^\star-\lfloor\alpha_i^\star\rfloor,
        \;
        \kappa_r^\uparrow \coloneqq
        \begin{cases}
            0,
            & \rho_i^\star=0\ \text{for all }i,\\[2pt]
            \displaystyle
            \max_{i:\rho_i^\star>0}
            \frac{1-\rho_i^\star}{b_i^\uparrow},
            & \text{otherwise.}
        \end{cases}
    \end{aligned}
\]
The term $\kappa_r^\uparrow\le 1/b_{\min}^{\uparrow}$ is the worst residual uplink-time overhead caused by integer quota rounding.
Combining the continuous optimum with this rounding overhead and the reduced downlink payload yields the following \emph{pathwise} per-round speedup guarantee over {\synfl}.

\begin{theorem}[Pathwise per-round transmission-time speedup]
    \label{thm:per_round_comm_speedup}
    Assume all link rates are positive and use the bandwidth-aware fractional allocation in \Cref{lem:optimal_continuous_uplink_allocation}.
    Implement the assignment by dependent rounding of $\alpha_i^\star=rq_i^\star$, followed by a uniformly random permutation of the resulting multiset of client labels.
    Define $\lambda\coloneqq b_{\min}^{\downarrow}/b_{\min}^{\uparrow}$, $G_\uparrow\coloneqq b_{\rm sum}^{\uparrow}/b_{\min}^{\uparrow}$, and $\omega_r\coloneqq b_{\min}^{\uparrow}\kappa_r^\uparrow$.
    Then, in every round $t$ and for \emph{every realization} of the quota rounding and permutation, the per-round transmission-time speedup satisfies the lower bound
    \begin{equation}
        \label{eq:dimensionless_total_round_speedup}
        \frac{T_{\downarrow\uparrow}^{\synfl}}
        {T_{\downarrow\uparrow}^{\algname}}
        \ge
        \frac{d}{r}\,
        \frac{1+1/\lambda}
        {1/G_{\uparrow}+1/\lambda+\omega_r/r},
    \end{equation}
    where $T_{\downarrow\uparrow}^{\synfl}$ and $T_{\downarrow\uparrow}^{\algname}$ denote the total downlink--uplink transmission times of one round of {\synfl} and of round $t$ of {\algname}, respectively.
\end{theorem}

The proof is given in Appendix~\ref{app:speedup}.
The bound \eqref{eq:dimensionless_total_round_speedup} holds deterministically for every realization of the randomized quota rounding, rather than only in expectation.
In \eqref{eq:dimensionless_total_round_speedup}, $\lambda$ is the slowest downlink-to-uplink rate ratio, $G_\uparrow = n{{b_{\operatorname{avg}}^\uparrow}}/{b_{\min}^\uparrow} \ge n$ (by defining ${b_{\operatorname{avg}}^\uparrow} \coloneqq b_{\rm sum}^{\uparrow} / n$) is the aggregate-to-bottleneck uplink ratio, and $\omega_r\le 1$ is the residual caused by integer quota rounding. In particular, $G_{\uparrow}=n$ for homogeneous uplinks, while $G_{\uparrow}/n = {{b_{\operatorname{avg}}^\uparrow}}/{b_{\min}^\uparrow}$ compares the average uplink rate with the slowest one and therefore isolates the degree of uplink heterogeneity.
The speedup in \eqref{eq:dimensionless_total_round_speedup} separates two contributions: the factor $d/r$ comes from compressing the transmitted update to an $r$-dimensional subspace, whereas the second factor captures the benefit of bandwidth-aware direction assignment under asymmetric links, together with the integer-rounding overhead.
The bandwidth-aware speedup factor is
\begin{equation}
    \label{eq:per_round_link_factor}
    \frac{1+1/\lambda}
    {1/G_{\uparrow}+1/\lambda+\omega_r/r}.
\end{equation}
To interpret this factor, consider the \emph{downlink-rich regime} where $b_{\min}^{\downarrow}=\mu b_{\rm sum}^{\uparrow}$ for some fixed $\mu>0$.
If the integer-rounding term $\omega_r/r$ is negligible, then \eqref{eq:per_round_link_factor} simplifies to
\[
    \frac{1+1/\lambda}{1/G_{\uparrow}+1/\lambda}
    =
    \frac{\mu}{\mu+1} G_{\uparrow} + \frac{1}{\mu+1}.
\]
Hence, the bandwidth-aware assignment factor scales as $\Theta(G_{\uparrow})$, approaching $(\mu/(\mu+1))G_{\uparrow}$ for large $G_{\uparrow}$.

\subsection{Convergence Analysis}

This subsection analyzes the convergence rate of {\algname}, which is based on the following assumptions.
Recall from \Cref{subsec:seeded_subspace_implementation} that $\mathcal F_t$ denotes the history before the round-$t$ subspace and assignment seeds are sampled.
Thus, $\bm x^t$ is $\mathcal F_t$-measurable.
At each round, the subspace seed $\mathcal S_t$ and the assignment seed $\mathcal A_t$ are sampled independently of $\mathcal F_t$ and of each other.

\begin{assumption}
    \label{ass:lower_bounded_objective_basic}
    $f^\star\coloneqq\inf_{\bm{x}} f(\bm{x})>-\infty$.
\end{assumption}

\begin{assumption}[Smoothness]
    \label{ass:smoothness_basic}
    Each local objective $f_i$ is $L_f$-smooth, namely,
    \begin{equation*}
        \|\nabla f_i(\bm{y})-\nabla f_i(\bm{x})\|\le L_f\|\bm{y}-\bm{x}\|,
        \qquad
        \forall \bm{x},\bm{y}\in\mathbb{R}^d.
    \end{equation*}
\end{assumption}

\begin{assumption}[Bounded data heterogeneity]
    \label{ass:bounded_heterogeneity_basic}
    There exists a constant $\Delta\ge 0$ such that
    \begin{equation*}
        \frac{1}{n}\sum_{i=1}^n
        \|\nabla f_i(\bm{x})-\nabla f(\bm{x})\|^2
        \le
        \Delta^2,
        \qquad \forall \bm{x}\in\mathbb{R}^d.
    \end{equation*}
\end{assumption}

\begin{assumption}[Orthonormality and isotropy of the random subspace]
    \label{ass:isotropy_basic}
    For any round $t \geq 0$, the columns of $\bm U^t$ are orthonormal almost surely and
    \[
        \mathbb{E}[\bm{U}^t\bm{U}^{t\top}\mid \mathcal F_t] = (r/d)\bm{I}_d.
    \]
\end{assumption}
The seeded construction in \Cref{subsec:seeded_subspace_implementation} satisfies this assumption and provides a memory-efficient implementation of $\bm{U}^t$.

To state the stochastic-oracle assumptions, let $\mathcal G$ denote the $\sigma$-field containing all information available immediately before an oracle query.
The query point $\bm x$ and orthonormal basis $\bm U$ are $\mathcal G$-measurable, whereas $\bm\xi$ denotes a fresh sample or mini-batch drawn after this history is fixed.

\begin{assumption}[Conditional unbiasedness]
    \label{ass:unbiased_stochastic_local_oracle_basic}
    For every client $i$ and every query described above,
    define $\widetilde{\bm{w}}_i=\bm{U}^{\top}\nabla F_i(\bm{x};\bm{\xi})$ and $\bm{w}_i=\bm{U}^{\top}\nabla f_i(\bm{x})$. Then
    \begin{equation*}
        \mathbb{E}\!\left[\widetilde{\bm{w}}_i \mid \mathcal{G}\right]=\bm{w}_i.
    \end{equation*}
\end{assumption}

\begin{assumption}\label{ass:bounded_stochastic_projected_variance_basic}
    There exist constants $\{\nu_i^2\}_{i=1}^n$ such that, for every client $i$ and every query described above,
    \begin{equation*}
        \begin{aligned}
            &\mathbb{E}\!\left[
            \left\|\bm{U}^{\top}
            \big(\nabla F_i(\bm{x};\bm{\xi})-\nabla f_i(\bm{x})\big)
            \right\|^2
            \,\middle|\,\mathcal{G}
            \right]
            \le (r/d) \nu_i^2.
        \end{aligned}
    \end{equation*}
\end{assumption}

Assumption~\ref{ass:bounded_stochastic_projected_variance_basic} controls the stochastic-gradient noise only within the queried subspace.
The factor $r/d$ separates the ambient noise-energy scale from the subspace dimension and arises naturally when the conditional noise is directionally spread.
Indeed, letting $\bm{\chi}_i=\nabla F_i(\bm{x};\bm{\xi})-\nabla f_i(\bm{x})$, the sufficient condition
\(
    \mathbb{E}[\bm{\chi}_i\bm{\chi}_i^\top\mid\mathcal G]
    \preceq (\nu_i^2/d)\bm I_d
\)
implies
\[
    \mathbb{E}[\|\bm U^\top\bm{\chi}_i\|^2\mid\mathcal G]
    =
    \operatorname{tr}\!\left(
    \bm U^\top
    \mathbb{E}[\bm{\chi}_i\bm{\chi}_i^\top\mid\mathcal G]
    \bm U
    \right)
    \le (r/d)\nu_i^2.
\]
The $r/d$ normalization makes the dimension dependence of the stochastic terms explicit but is not required for convergence.
If the projected variance is instead bounded by a generic constant $\bar\nu_i^2$, the same results follow by replacing $\nu_i^2$ with $(d/r)\bar\nu_i^2$.
This changes only the noise-dependent constants, not the decay order in $T$.

Throughout this section, define constants
\begin{align*}
    &q_{\min} \coloneqq\min_{1\le i\le n}q_i,\;
    A_{\bm{q}} \coloneqq\frac{2}{n^2}\sum_{i=1}^n\frac{1}{q_i},\;
    \nu_{\bm{q}}^2 \coloneqq\frac{1}{n^2}\sum_{i=1}^n\frac{\nu_i^2}{q_i^2},
    \\
    &R_{\bm{q}}
    \coloneqq
    3\mathrm{e}^2L_f^2
    \left(
    \frac{1}{n^2}\sum_{i=1}^n\frac{1}{q_i^2}
    \right)^2,
    \\
    &D_{\bm{q}}
    \coloneqq
    \mathrm{e}^2L_f^2
    \left(
    \frac{1}{n^2}\sum_{i=1}^n\frac{1}{q_i^2}
    \right)
    \left(
    \frac{3\Delta^2}{nq_{\min}^2}
    +3\nu_{\bm{q}}^2
    \right),
\end{align*}
where $\mathrm{e}$ denotes Euler's number.

\subsubsection*{Technical challenges and main results.}
For {\algname}, client $i$ computes stochastic gradients along the local trajectory $\bm{x}_i^{t,\ell}$ and projects them onto its assigned directions; this trajectory depends on the current assignment and the preceding stochastic projected-gradient coordinates.
A tempting argument that treats the $L$ inner steps as repeated unbiased common-point estimators is therefore false.
After the first inner step, client $i$ computes its stochastic gradient at $\bm{x}_i^{t,\ell}$, and this local point is itself determined by the current assignment $\tau_t(1:r)$ and by the previous projected-gradient coordinates on the assigned directions.
Hence, the same random assignment appears both in the importance weight and in the point at which the gradient is evaluated.
Conditioning on the local trajectories therefore destroys the simple marginal-unbiasedness identity, i.e.,
\[
    \mathbb{E}_{\tau_t}\!\left[\frac{\bm{u}_k^{t\top}\nabla f_{\tau_t(k)}(\bm{x}_{\tau_t(k)}^{t,\ell})}{nq_{\tau_t(k)}}\right]
    \neq
    \sum_{i=1}^n q_i \cdot \frac{\bm{u}_k^{t\top}\nabla f_i(\bm{x}_i^{t,\ell})}{nq_i},
\]
because the actual {\algname} projected-gradient coordinate is evaluated at the assignment-dependent point $\bm{x}_{\tau_t(k)}^{t,\ell}$ rather than at the common point $\bm{x}^t$.
This coupling is significant: if untreated, it creates an assignment-dependent bias and trajectory drift that can accumulate over the local loop and invalidate the descent argument.
Our proof therefore introduces a \emph{frozen importance-weighted estimator} evaluated at the common global point, where unbiasedness can still be proved, and then decomposes the actual multi-step update into the frozen descent term, a trajectory-drift term, and a martingale-noise term.

The following theorem establishes the convergence of {\algname}. Its proof is given in Appendix~\ref{app:convergence}.

\begin{theorem}[Nonconvex convergence of {\algname}]
    \label{thm:heter_nonconvex_plus}
    Suppose that \Cref{ass:smoothness_basic,ass:isotropy_basic,ass:lower_bounded_objective_basic,ass:unbiased_stochastic_local_oracle_basic,ass:bounded_stochastic_projected_variance_basic,ass:bounded_heterogeneity_basic} hold and that the stepsizes satisfy
    \begin{equation}
        \begin{aligned}
            \!\!\frac{L_fL\gamma}{nq_{\min}} \!\le\! 1,\,
            L_f\eta L\gamma(1\!\!+\!\!A_{\bm q})
            \!+\!L^2\gamma^2R_{\bm q} (
            1\!+\!2L_f\eta L\gamma)
            \!\le\!\frac14.
        \end{aligned}
        \label{eq:heter_stepsize_condition}
    \end{equation}
    Then, the iterates of {\algname} satisfy
    \begin{align}
        &\frac{1}{T}\sum_{t=0}^{T-1}
        \mathbb{E}\|\nabla f(\bm{x}^t)\|^2
        \le
        \frac{2d(f(\bm{x}^0)-f^\star)}{\eta L\gamma rT}
        +\frac{4L_f\eta L\gamma\Delta^2}{nq_{\min}}
        \nonumber\\
        &\qquad\qquad+4L_f\eta\gamma\nu_{\bm q}^2
        +2L^2\gamma^2
        \left(
        1+2L_f\eta L\gamma
        \right)D_{\bm{q}}.
        \label{eq:heter_avg_bound}
    \end{align}
\end{theorem}

By properly selecting $\eta$ and $\gamma$ in \eqref{eq:heter_avg_bound}, we immediately obtain the following stationarity guarantee.

\begin{samepage}
    \begin{corollary}[Explicit rate of {\algname}]
        \label{cor:heter_o_one_over_sqrt_t_plus}
        Under the conditions of \Cref{thm:heter_nonconvex_plus}, fix a constant $c>0$, set $\eta=1$ and $\gamma=(c/L)\sqrt{d/(rT)}$.
        For sufficiently large $T$ such that \eqref{eq:heter_stepsize_condition} holds, we have
        \begin{align}
            &\min_{0\le t\le T-1}
            \mathbb{E}\|\nabla f(\bm{x}^t)\|^2
            \nonumber\\
            \le&
            \Bigg[
            \frac{2(f(\bm{x}^0)-f^\star)}{c}
            +\frac{4L_fc\Delta^2}{nq_{\min}}
            +\frac{4L_fc}{L}\nu_{\bm q}^2
            \Bigg]\sqrt{\frac{d}{rT}}
            \nonumber\\
            &+
            2c^2D_{\bm q}\frac{d}{rT}
            \left(
            1+2L_fc\sqrt{\frac{d}{rT}}
            \right).
            \label{eq:heter_rate_bound}
        \end{align}
    \end{corollary}
\end{samepage}

The factor $d/r$ in the $\mathcal{O}(\sqrt{d/(rT)})$ rate reflects the cost of subspace updates: by isotropy, an $r$-dimensional random subspace captures an $r/d$ fraction of the full-gradient energy in expectation. Increasing $r$ therefore provides more descent information per round, but also increases the per-round payload of $r$ scalar coordinates.
The $\bm q$-dependent constants expose a tradeoff: bandwidth-aware assignments reduce per-round transmission time but may amplify importance-weighted noise.

\section{Numerical Experiments}\label{sec:experiments}

\subsection{Experimental Setup}

We fine-tune OPT-1.3B~\cite{zhang2022opt}, a pretrained decoder-only Transformer language model with $24$ layers and hidden size $2{,}048$, on two text classification benchmarks.
SST-2~\cite{socher2013recursive,wang2018glue} is binary sentiment classification of movie-review sentences ($67{,}349$ training examples), and BoolQ~\cite{clark2019boolq,wang2019superglue} is yes/no question answering in which each question is paired with a Wikipedia passage ($9{,}427$ training examples), so its inputs are much longer.
The training set is split among $n=10$ clients, about $6.7$k (SST-2) and $0.94$k (BoolQ) examples each, with a Dirichlet $\alpha=1.0$ label partition~\cite{hsu2019measuring}, and all clients participate in every round.
The pretrained backbone is frozen, and LoRA adapters~\cite{hu2022lora} are inserted only into the query and value projections of every Transformer layer, with rank $8$ and scaling factor $16$ on SST-2 and rank $32$ and scaling factor $64$ on BoolQ, yielding $d=1{,}572{,}864$ and $d=6{,}291{,}456$ trainable coordinates, respectively.
We use $L=5$ local steps; the compressed configurations are $r\in\{5\text{k},10\text{k}\}$ on SST-2 and $r\in\{0.2d,0.3d\}$ on BoolQ, and both datasets also use $r=d$.
Local updates use SGD with batch size $8$ and a cosine learning-rate schedule, with learning rates chosen from a grid.
Within each seed, all methods share the same initialization and data partition, and results are averaged over three seeds.

\begin{figure*}[!t]
    \centering
    \includegraphics[width=\textwidth]{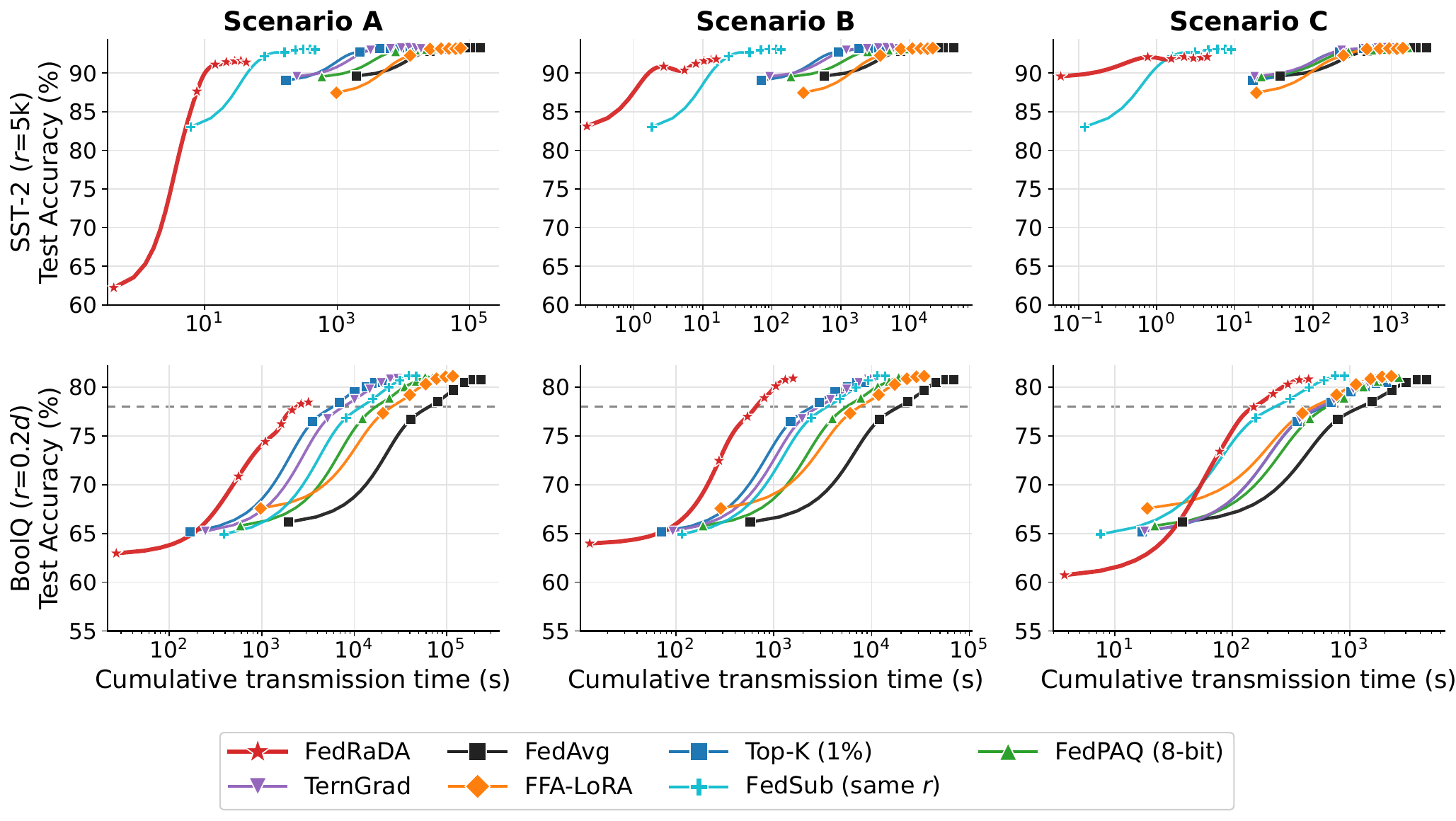}
    \caption{OPT-1.3B test accuracy versus cumulative transmission time on SST-2 (top, $r=5$k) and BoolQ (bottom, $r=0.2d$) in Scenarios A--C for {\algname} and the baselines; farther left is more communication-efficient, and dashed lines mark the targets in \Cref{tab:speedup}. Curves show test accuracy averaged over three seeds at each evaluation round, and within each seed, methods share the same initialization; curves start at the first evaluation (round $20$ on SST-2, round $5$ on BoolQ), so their starting points reflect the training progress and transmission time accumulated by then.}
    \label{fig:time_baselines}
\end{figure*}

\begin{table*}[!t]
    \caption{Transmission-time speedup to the target accuracy ($90\%$ on SST-2, $78\%$ on BoolQ), normalized by {\algname} with $r=d$ within each scenario (three-seed means). Where two values of $r$ are listed, the first applies to SST-2 and the second to BoolQ.}
    \label{tab:speedup}
    \centering
    \small
    \renewcommand{\arraystretch}{1.3}
    \setlength{\tabcolsep}{11pt}
    \begin{tabular*}{0.92\textwidth}{@{\extracolsep{\fill}}lcccccc@{}}
        \toprule
        & \multicolumn{6}{c}{Speedup ($\times$)} \\
        \cmidrule(l){2-7}
        & \multicolumn{3}{c}{SST-2} & \multicolumn{3}{c}{BoolQ} \\
        \cmidrule(lr){2-4}\cmidrule(l){5-7}
        Method & A & B & C & A & B & C \\
        \midrule
        {\algname} with $r=5$k (resp. $0.2d$)       & \textbf{13.1} & \textbf{105} & \textbf{210} & \textbf{3.33} & \textbf{5.61} & \textbf{5.14} \\
        {\algname} with $r=10$k (resp. $0.3d$)      & 3.35 & 62.9 & 105 & 2.99 & 3.33 & 3.85 \\
        {\algname} with $r=d$                 & \multicolumn{3}{c}{1.00 (reference)} & \multicolumn{3}{c}{1.00 (reference)} \\
        \midrule
        {\algname} with $r=d$, uniform $\bm{q}$   & 0.213 & 0.586 & 0.995 & 0.654 & 0.691 & 0.944 \\
        FedAvg                                & 0.023 & 0.076 & 0.329 & 0.137 & 0.175 & 0.608 \\
        FedPAQ ($8$-bit)                      & 0.076 & 0.231 & 0.567 & 0.525 & 0.614 & 1.21 \\
        TernGrad                              & 0.181 & 0.472 & 0.693 & 1.25 & 1.25 & 1.48 \\
        Top-K ($1\%$)                         & 0.264 & 0.617 & 0.729 & 1.32 & 1.18 & 1.12 \\
        FFA-LoRA                              & 0.034 & 0.114 & 0.493 & 0.316 & 0.404 & 1.40 \\
        FedSub ($r=5$k / $0.2d$)              & 4.31 & 14.4 & 62.0 & 0.709 & 0.905 & 3.14 \\
        \bottomrule
    \end{tabular*}
\end{table*}

We compare with FedAvg~\cite{mcmahan2017communication}, per-tensor $8$-bit FedPAQ~\cite{reisizadeh2020fedpaq}, scaled-ternary TernGrad~\cite{wen2017terngrad}, and Top-K with error feedback, retaining $1\%$ of the coordinates~\cite{stich2018sparsified}; all four retain a full-dimensional downlink.
We further include two methods that also shrink the downlink.
FFA-LoRA~\cite{sun2024improving} freezes the LoRA $\bm A$ matrices and trains and exchanges only $\bm B$, halving the payload in both directions.
The subspace method FedSub~\cite{zhang2025efficient} has all clients update the same $r$-dimensional random subspace, refreshed every round; we apply it to the flattened LoRA vector with the same $r$ as the primary {\algname} configuration on each dataset.
To isolate the assignment rule, we also run {\algname} at $r=d$ with uniform quotas $q_i=1/n$.

We follow the system model in \Cref{subsec:comm_compare}, modeling each round's communication as a common downlink broadcast followed by parallel client uploads.
We generate each bandwidth realization once using a fixed bandwidth seed and hold it constant across rounds; every method and training run uses the same realized links.
Scenario A is a single-straggler stress test, with nine uplinks near $100$ Mbps and one near $1$ Mbps and downlinks $8$--$15\times$ faster.
Scenario B represents a mixed network, with three, five, and two clients near $50$, $10$, and $2$ Mbps, respectively, and downlinks $5$--$10\times$ faster.
Scenario C is a near-homogeneous, near-symmetric control, with uplinks near $50$ Mbps and downlinks $1.2$--$2\times$ faster.
Cumulative transmission time is simulated using these link rates and method-specific per-round message sizes (full-precision values and Top-K indices in $32$ bits, with quantization scales included).

We evaluate transmission time to isolate the effects of compression and bandwidth-aware assignment under identical link conditions, consistent with our theoretical model.
Differences in learning progress are retained through the rounds each method needs to reach the target accuracy.
Simulating the latency of local training, subspace operations, compression, server processing, and queueing would require additional calibration for the hardware, implementation, and deployment.
These costs may differ across methods and are not assumed negligible; they are excluded from the simulated time axis.
The reported speedups therefore quantify transmission savings, rather than end-to-end wall-clock acceleration.

\subsection{Comparison with Baselines}\label{subsec:opt-results}

\Cref{fig:time_baselines} plots test accuracy against cumulative transmission time, and \Cref{tab:speedup} reports speedups to $90\%$ accuracy on SST-2 and $78\%$ on BoolQ, normalized by {\algname} with $r=d$ within each scenario.
With $r=5$k on SST-2 and $r=0.2d$ on BoolQ, {\algname} reaches the target with the least simulated transmission time in all six settings, achieving $3.0$--$7.3\times$ and $1.6$--$4.5\times$ speedups over the strongest baseline on the two datasets, respectively.
All methods reach the prescribed targets.

FedPAQ, TernGrad, and Top-K compress uploads but retain a full-dimensional downlink broadcast, whose cost limits the benefit of upload compression, particularly in the near-symmetric Scenario C.
FFA-LoRA reduces both directions but, like FedSub, retains a separate reduced update from each client.
At the same subspace dimension, FedSub requires every client to upload $r$ coordinates, whereas {\algname} partitions them across clients, reducing the aggregate upload from $nr$ to $r$ scalars.
Assigning smaller blocks to slower links shortens the longest parallel upload while retaining the same $r$-dimensional downlink as FedSub.
The advantage over FedSub in all six settings thus extends beyond dimensionality reduction, although the target-time comparison also reflects differences in their optimization updates.

The larger gains over baselines retaining a full-dimensional downlink on SST-2 partly reflect its stronger compression: $d/r\approx315$, compared with $d/r=5$ on BoolQ, consistent with \Cref{thm:per_round_comm_speedup}.
Per-round savings can nevertheless be partly offset by additional training rounds.
In BoolQ Scenario A, the per-round transmission-time speedup over FedAvg is $73.0\times$, whereas the speedup to the target is $24.3\times$ because {\algname} requires more rounds.

\subsection{Ablation Study}

\begin{figure*}[!t]
    \centering
    \includegraphics[width=\textwidth]{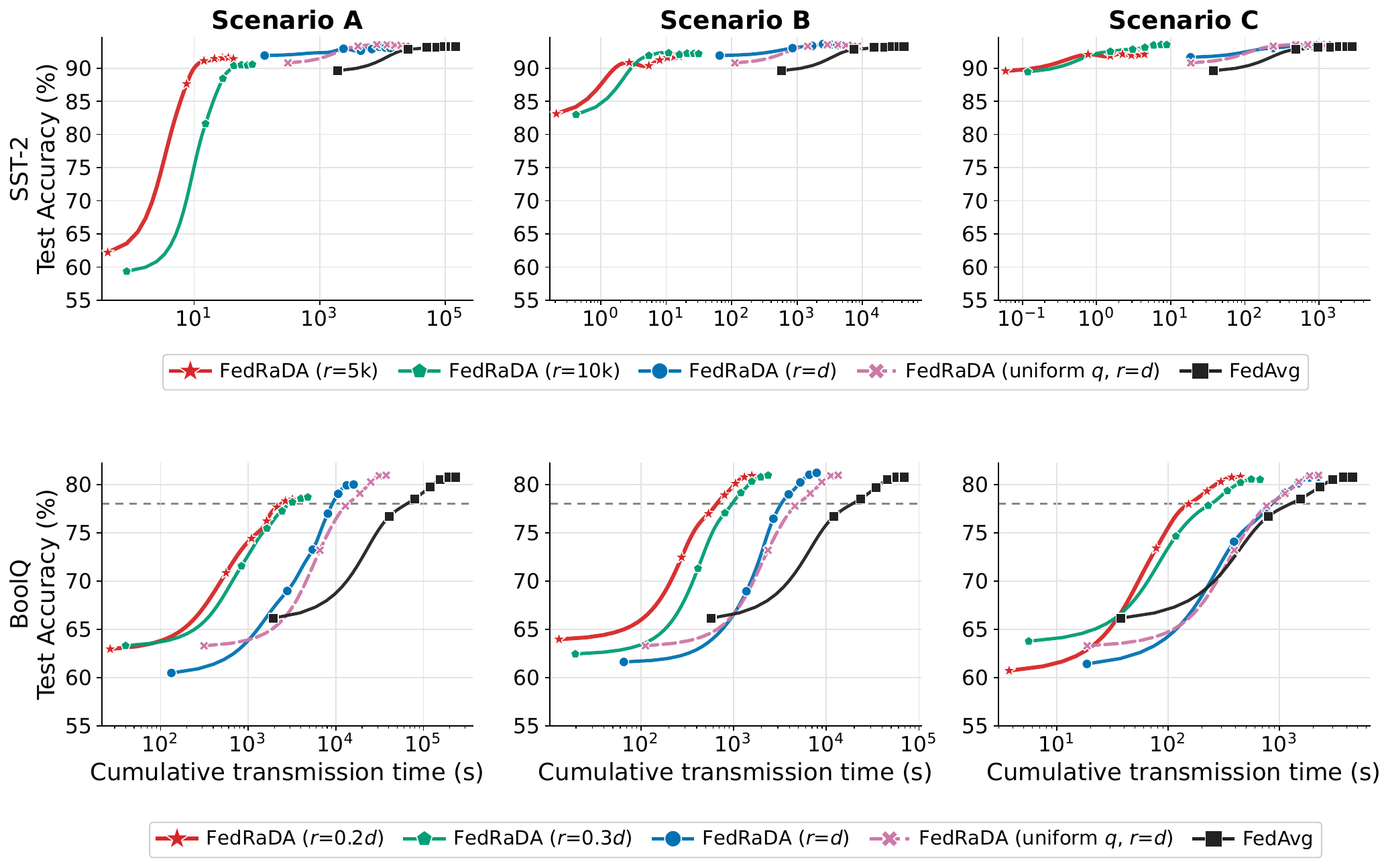}
    \caption{Ablation on SST-2 (top) and BoolQ (bottom): test accuracy versus cumulative transmission time in Scenarios A--C for {\algname} with different $r$ and quota rules, with FedAvg as a reference. Curves are three-seed means as in \Cref{fig:time_baselines}. Farther left is more communication-efficient, and dashed lines mark the targets in \Cref{tab:speedup}.}
    \label{fig:boolq_time_ablation}
\end{figure*}

\Cref{tab:speedup,fig:boolq_time_ablation} examine the effects of the subspace dimension and the assignment rule.

\subsubsection*{Effect of the subspace dimension}
The most compressed configuration reaches the target with the least transmission time in every scenario, achieving $13.1$--$210\times$ speedups over $r=d$ on SST-2 and $3.33$--$5.61\times$ on BoolQ; the intermediate configurations lie between these two extremes.
Reducing $r$ decreases both downlink and uplink payloads, but an isotropic subspace may capture only an $r/d$ fraction of the full-gradient energy in expectation, as reflected in \Cref{cor:heter_o_one_over_sqrt_t_plus}.
For the tested dimensions and targets, the communication savings outweigh any associated increase in the required number of rounds.

\subsubsection*{Effect of the assignment rule}
At $r=d$, bandwidth-aware quotas yield per-round speedups of $2.35\times$, $1.71\times$, and $1.00\times$ over uniform quotas in Scenarios A--C, respectively, on both datasets.
With the dimension fixed, the two rules have the same downlink and aggregate uplink payloads.
In Scenario A, bandwidth-aware quotas alleviate the bottleneck created by assigning equal loads to the $1$ Mbps client and the faster clients, while the unchanged downlink cost limits the total round-time gain.
In the near-homogeneous Scenario C, the two rules nearly coincide, giving essentially equal per-round costs and similar target times, with only a $1.06\times$ target-time gain on BoolQ.

In Scenario A, the target-time gains over uniform quotas are $4.69\times$ on SST-2 and $1.53\times$ on BoolQ, despite the same $2.35\times$ per-round advantage.
The required round counts therefore reinforce the communication benefit on SST-2 but partially offset it on BoolQ.
This distinction is consistent with the $\bm q$-dependent noise and drift terms in \eqref{eq:heter_avg_bound}, which account for the influence of assignment probabilities on optimization.

\section{Conclusion}

We presented {\algname}, which makes communication load allocation part of the optimization design for synchronous FL over asymmetric links. Its key idea is to distribute the coordinates of one shared subspace update according to uplink capacities and account for unequal assignment probabilities through importance-weighted local steps. Clients refine disjoint coordinate blocks over multiple local steps, and the server assembles their contributions into a compact update. We established a transmission-time speedup bound valid for every quota realization and nonconvex convergence under non-IID data despite assignment-dependent local trajectories. Experiments on OPT-1.3B fine-tuning demonstrated substantial savings in simulated transmission time to target accuracy. These results demonstrate that adapting optimization workloads to heterogeneous uplink capacities can alleviate communication bottlenecks and reduce transmission time while preserving synchronous coordination.

\appendices
\input{appendices.tex}

\IEEEtriggeratref{47}
\bibliographystyle{IEEEtran}
\bibliography{ref}

\end{document}

%% file: appendices.tex
\section{Proof of Lemma~\ref{lem:quota_assignment_marginal_law}}\label{app:quota}

\begin{proof}
    Fix a round $t$ and condition on a realized quota vector
    \(
        (M_1^t,\dots,M_n^t)=(m_1,\dots,m_n)
        \text{ with }
        \sum_{i=1}^n m_i=r.
    \)
    The uniformly random permutation of the multiset is equivalently a uniformly random element of
    \[
        \Omega_{\bm{m}}
        \coloneqq
        \!\left\{\!
        (s_1,\dots,s_r)\in\{1,\dots, n\}^r:
        \begin{gathered}
            \left|\{k:s_k=i\}\right|=m_i,\;\\
            i=1,\dots,n
        \end{gathered}
        \!\right\}\!.
    \]
    The number of distinct label sequences in this set is
    \[
        |\Omega_{\bm{m}}| = \frac{r!}{\prod_{j=1}^n m_j!}.
    \]
    For a fixed position $k$ and client $i$, let
    \[
        \Omega_{\bm{m}}(k,i)
        \coloneqq
        \{(s_1,\dots,s_r)\in\Omega_{\bm{m}}:s_k=i\}.
    \]
    If $m_i=0$, then $\Omega_{\bm{m}}(k,i)$ is empty and the desired probability is zero.
    If $m_i\ge 1$, fixing $s_k=i$ leaves $r-1$ positions to be filled with $m_i-1$ copies of label $i$ and $m_j$ copies of label $j$ for each $j\ne i$.
    Hence,
    \[
        |\Omega_{\bm{m}}(k,i)|
        =
        \frac{(r-1)!}{(m_i-1)!\prod_{j\ne i}m_j!}.
    \]
    Since the permutation is uniform over $\Omega_{\bm{m}}$,
    \[
        \begin{aligned}
            &\mathbb{P}\!\left(
            \tau_t(k)\!=\!i
            \,\middle|\,
            M_1^t\!=\!m_1,\dots,M_n^t\!=\!m_n
            \right)\\
            &= \frac{|\Omega_{\bm{m}}(k,i)|}
            {|\Omega_{\bm{m}}|}
            =\frac{m_i}{r}.
        \end{aligned}
    \]
    Therefore, for the random quota vector,
    \[
        \mathbb{P}(\tau_t(k)=i\mid M_1^t,\dots,M_n^t)
        ={M_i^t}/{r}.
    \]
    Taking expectation over the quota rounding and using the tower property gives the unconditional marginal law \eqref{eq:conditional_marginal_quota_assignment}.
\end{proof}

\section{Proof of Lemma~\ref{lem:optimal_continuous_uplink_allocation}}\label{app:allocation}

\begin{proof}
    For any feasible allocation in \eqref{eq:continuous_uplink_load_balancing}, let
    \(
        s\coloneqq\max_i {\alpha_i}/{b_i^\uparrow}.
    \)
    Because $\alpha_i\leq s b_i^\uparrow$ for every $i$, we have
    \[
        r=\sum_i\alpha_i\leq s\sum_i b_i^\uparrow=s b_{\rm sum}^\uparrow.
    \]
    It follows that $s\geq r/b_{\rm sum}^\uparrow$, so the objective is at least $rB/b_{\rm sum}^\uparrow$.
    The allocation
    \(
        \alpha_i^\star=r {b_i^\uparrow}/{b_{\rm sum}^\uparrow}
    \)
    is feasible and satisfies $\alpha_i^\star B/b_i^\uparrow=rB/b_{\rm sum}^\uparrow$ for every $i$, and hence attains this lower bound.
    To prove uniqueness, suppose an optimizer with $s^\star=r/b_{\rm sum}^\uparrow$ satisfies $\alpha_j<s^\star b_j^\uparrow$ for some $j$.
    Since $\alpha_i\leq s^\star b_i^\uparrow$ for all $i$, this would imply
    \[
        \sum_i\alpha_i<s^\star\sum_i b_i^\uparrow=r,
    \]
    contradicting feasibility.
    Thus, every optimizer must satisfy $\alpha_i=s^\star b_i^\uparrow=\alpha_i^\star$ for all $i$.
    Finally, $q_i^\star=\alpha_i^\star/r=b_i^\uparrow/b_{\rm sum}^\uparrow$.
\end{proof}

\section{Proof of Theorem~\ref{thm:per_round_comm_speedup}}\label{app:speedup}

\begin{proof}
    For a full-update synchronous FL method, the server broadcasts a $d$-dimensional vector and every client uploads a $d$-dimensional vector.
    Since synchronous communication is limited by the slowest participating link,
    \[
        T_{\downarrow}^{\synfl}={dB}/{b_{\min}^{\downarrow}},
        \quad
        T_{\uparrow}^{\synfl}=\max_i {dB}/{b_i^\uparrow}={dB}/{b_{\min}^{\uparrow}}.
    \]
    Thus, the full-update synchronous round cost is
    \begin{equation}
        \label{eq:synfl_round_time}
        T_{\downarrow\uparrow}^{\synfl}
        = {dB}/{b_{\min}^{\downarrow}}
        + {dB}/{b_{\min}^{\uparrow}}.
    \end{equation}

    For {\algname}, the server broadcasts the $r$-dimensional step vector, up to lower-order random-seed overhead, so
    \[
        T_{\downarrow}^{\algname}={rB}/{b_{\min}^{\downarrow}}.
    \]
    Given realized integer quotas $M_i^t$, the uplink time in round $t$ is
    \[
        T_{\uparrow}^{\algname}=B\max_i {M_i^t}/{b_i^\uparrow}.
    \]
    By Lemma~\ref{lem:optimal_continuous_uplink_allocation}, the ideal fractional quotas are $\alpha_i^\star=r b_i^\uparrow/b_{\rm sum}^\uparrow$ and have the common uplink finishing time $rB/b_{\rm sum}^\uparrow$.
    The actual algorithm uses integer quotas.
    Dependent rounding gives, for every realized quota vector,
    \[
        \begin{aligned}
            &M_i^t
            =\lfloor\alpha_i^\star\rfloor+Z_i^t,
            \qquad Z_i^t\in\{0,1\},\\
            &\sum_iM_i^t
            =r,
            \qquad
            \mathbb{E}[M_i^t]=\alpha_i^\star.
        \end{aligned}
    \]
    Writing $\rho_i^\star=\alpha_i^\star-\lfloor\alpha_i^\star\rfloor$, pathwise,
    \[
        \frac{M_i^tB}{b_i^{\uparrow}}
        =
        \begin{cases}
            \displaystyle
            \frac{rB}{b_{\rm sum}^{\uparrow}}
            -
            \frac{\rho_i^\star B}{b_i^\uparrow},
            & Z_i^t=0,\\[8pt]
            \displaystyle
            \frac{rB}{b_{\rm sum}^{\uparrow}}
            +
            \frac{(1-\rho_i^\star)B}{b_i^\uparrow},
            & Z_i^t=1.
        \end{cases}
    \]
    If $Z_i^t=1$, then necessarily $\rho_i^\star>0$; hence, taking the maximum over clients yields
    \[
        T_{\uparrow}^{\algname}
        \le {rB}/{b_{\rm sum}^{\uparrow}}
        + B\kappa_r^\uparrow.
    \]
    Adding the downlink time gives
    \begin{equation}
        \label{eq:total_round_time_rada}
        T_{\downarrow\uparrow}^{\algname}
        \le {rB}/{b_{\min}^{\downarrow}}
        + {rB}/{b_{\rm sum}^{\uparrow}}
        + B\kappa_r^\uparrow.
    \end{equation}
    Dividing \eqref{eq:synfl_round_time} by \eqref{eq:total_round_time_rada} gives
    \begin{equation*}
        \frac{T_{\downarrow\uparrow}^{\synfl}}{T_{\downarrow\uparrow}^{\algname}}
        \ge \left(\frac{d}{b_{\min}^{\downarrow}}+\frac{d}{b_{\min}^{\uparrow}}\right)
        \Bigg/
        \left(\frac{r}{b_{\min}^{\downarrow}}
        + \frac{r}{b_{\rm sum}^{\uparrow}}
        + \kappa_r^\uparrow\right).
    \end{equation*}
    Finally, multiplying the numerator and denominator in the above by $b_{\min}^{\uparrow}$ and substituting
    $\lambda=b_{\min}^{\downarrow}/b_{\min}^{\uparrow}$,
    $G_\uparrow=b_{\rm sum}^{\uparrow}/b_{\min}^{\uparrow}$ and
    $\omega_r=b_{\min}^{\uparrow}\kappa_r^\uparrow$
    gives the equivalent factorized form \eqref{eq:dimensionless_total_round_speedup}.
\end{proof}

\section{Proof of Theorem~\ref{thm:heter_nonconvex_plus}}\label{app:convergence}

The proof expresses one communication round as an unbiased common-point estimator plus trajectory-drift and martingale-noise remainders, bounds these terms separately, and combines them in a one-step descent argument. Fix an outer round $t$ and retain the notation $\bm U^t$, $\bm w^t=\bm U^{t\top}\nabla f(\bm x^t)$, $\tau_t(1:r)$, $\mathcal K_i^t$, $\bm z_i^{t,\ell}$, and $\bm x_i^{t,\ell}$ from Section~\ref{sec:algodev}. Since the assignment seed is independent of $\mathcal F_t$ and the subspace seed, \eqref{eq:conditional_marginal_quota_assignment} also gives $\mathbb P(\tau_t(k)=i\mid\mathcal F_t,\bm U^t)=q_i$, and hence $\mathbb P(\tau_t(k)=i\mid\bm x^t,\bm U^t)=q_i$. This conditional marginal law is the only distributional property of the assignment used below; independence across directions is not required.

\subsection{Preliminaries and Gradient-Energy Conversion}
The algorithm updates subspace coordinates, whereas the stationarity guarantee concerns the full gradient. The following identity connects these two quantities and will be used when combining the error bounds.

\begin{lemma}[Subspace gradient energy]
    \label{prop:subspace_full_gradient_basic}
    Under Assumption~\ref{ass:isotropy_basic},
    \[
        \mathbb{E}\!\left[\|\bm{w}^t\|^2\,\middle|\,\bm{x}^t\right]
        = (r/d) \|\nabla f(\bm{x}^t)\|^2.
    \]
\end{lemma}
\begin{proof}
    Since $\|\bm{w}^t\|^2=\nabla f(\bm{x}^t)^\top\bm{U}^t\bm{U}^{t\top}\nabla f(\bm{x}^t)$, the claim follows by conditioning on $\bm{x}^t$ and applying Assumption~\ref{ass:isotropy_basic}.
\end{proof}

For the inner-loop analysis, define the round-$t$ filtration
\begin{equation}
    \begin{aligned}
        &\mathcal{H}_{t,0}
        \coloneqq
        \mathcal F_t\vee\sigma(\bm{U}^t,\tau_t(1:r)),\\
        &\mathcal{H}_{t,\ell+1}
        \coloneqq
        \mathcal H_{t,\ell}\vee
        \sigma\!\big(\{\bm{\xi}_i^{t,\ell}\}_{i=1}^n\big).
    \end{aligned}
    \label{eq:inner_filtration}
\end{equation}
Here, $\mathcal H_{t,\ell}$ contains all information available immediately before the clients draw their fresh samples or mini-batches at inner step $\ell$.
For every client $i$ and inner step $\ell$, define the exact and stochastic local projected-gradient vectors
\begin{equation*}
    \bm{w}_i^{t,\ell}
    \coloneqq
    \bm{U}^{t\top}\nabla f_i(\bm{x}_i^{t,\ell}),
    \quad
    \widetilde{\bm{w}}_i^{t,\ell}
    \coloneqq
    \bm{U}^{t\top}\nabla F_i(\bm{x}_i^{t,\ell};\bm{\xi}_i^{t,\ell}),
\end{equation*}
and set $\bm w_i^t\coloneqq\bm w_i^{t,0}=\bm U^{t\top}\nabla f_i(\bm x^t)$. Then $\bm w^t=n^{-1}\sum_i\bm w_i^t$; moreover, $\bm{x}_i^{t,\ell}$ and $\bm{w}_i^{t,\ell}$ are $\mathcal{H}_{t,\ell}$-measurable, whereas $\widetilde{\bm w}_i^{t,\ell}$ is $\mathcal H_{t,\ell+1}$-measurable.
Consequently, Assumptions~\ref{ass:unbiased_stochastic_local_oracle_basic} and \ref{ass:bounded_stochastic_projected_variance_basic} apply at inner step $\ell$ with $\mathcal G=\mathcal H_{t,\ell}$, $\bm x=\bm x_i^{t,\ell}$, $\bm U=\bm U^t$, and $\bm\xi=\bm\xi_i^{t,\ell}$.

\subsection{Assignment Projectors and Vector Local Update}

For each client $i$, define the diagonal \emph{assignment projector}
\begin{equation*}
    \bm{P}_i^t
    \coloneqq
    \mathrm{diag}\big(\mathbf{1}\{\tau_t(1)=i\},\dots,\mathbf{1}\{\tau_t(r)=i\}\big)
    \in\mathbb{R}^{r\times r}.
\end{equation*}
Then, the support of $\bm{P}_i^t$ is exactly the set of coordinates assigned to client $i$, and the projectors satisfy
\begin{equation*}
    \sum_{i=1}^n \bm{P}_i^t = \bm{I}_r,
    \qquad
    \bm{P}_i^t\bm{P}_j^t=\bm{0}\quad (i\neq j).
\end{equation*}

The coordinate update \eqref{eq:inner_scalar_update} can be written compactly as
\begin{equation}
    \bm{z}_i^{t,\ell+1}
    =
    \bm{z}_i^{t,\ell}
    -
    \gamma\frac{1}{nq_i}\bm{P}_i^t\widetilde{\bm{w}}_i^{t,\ell}.
    \label{eq:vector_inner_update}
\end{equation}
\subsection{Frozen Estimator, Local Drift, and Martingale-Noise Decomposition}

We define the \emph{frozen importance-weighted estimator}
\begin{equation}
    \widehat{\bm{w}}^t
    \coloneqq
    \sum_{i=1}^n \frac{1}{nq_i}\bm{P}_i^t \bm{w}_i^t.
    \label{eq:frozen_estimator}
\end{equation}
We further define the local-drift remainder
\begin{equation}
    \bm{r}^t
    \coloneqq
    \gamma\sum_{\ell=0}^{L-1}
    \sum_{i=1}^n \frac{1}{nq_i}\bm{P}_i^t(\bm{w}_i^{t,\ell}-\bm{w}_i^t),
    \label{eq:drift_remainder}
\end{equation}
and the per-step and accumulated martingale-noise remainders
\begin{equation*}
    \bm{\zeta}^{t,\ell}
    \coloneqq
    \sum_{i=1}^n \frac{1}{nq_i}\bm{P}_i^t(\widetilde{\bm{w}}_i^{t,\ell}-\bm{w}_i^{t,\ell}),
    \qquad
    \bm{\zeta}^t
    \coloneqq
    \gamma\sum_{\ell=0}^{L-1}\bm{\zeta}^{t,\ell}.
\end{equation*}
Summing \eqref{eq:vector_inner_update} over the local steps and aggregating the disjoint coordinate blocks as in Section~\ref{sec:algodev} gives
\begin{align}
    \bm{x}^{t+1}
    &=
    \bm{x}^t-
    \eta\gamma\bm{U}^t
    \sum_{\ell=0}^{L-1}\sum_{i=1}^n
    \frac{1}{nq_i}\bm{P}_i^t\widetilde{\bm{w}}_i^{t,\ell}
    \nonumber\\
    &=
    \bm{x}^t-\eta \bm{U}^t\big(L\gamma\widehat{\bm{w}}^t+\bm{r}^t+\bm{\zeta}^t\big).
    \label{eq:global_recursion_frozen}
\end{align}

\begin{remark}[Why the frozen-plus-martingale decomposition is needed]
    For $\ell\ge 1$, the local points $\bm{x}_i^{t,\ell}$ depend on the current assignment $\tau_t(1:r)$ and on the previously sampled inner-loop stochastic gradients. Hence, the pathwise quantity $\sum_i ({1}/{nq_i}) \bm{P}_i^t\widetilde{\bm{w}}_i^{t,\ell}$ is generally \emph{not} conditionally unbiased after conditioning on the local trajectories. The frozen estimator \eqref{eq:frozen_estimator} avoids this issue because it is evaluated at the common point $\bm{x}^t$, which is fixed before the current assignment and inner-loop samples are revealed. The additional remainder $\bm{\zeta}^t$ then isolates the fresh stochastic noise generated along the local trajectory and can be handled through the martingale structure induced by \eqref{eq:inner_filtration}.
\end{remark}

\subsection{Frozen-Estimator Variance Bound}

Let \(\bm{e}_i^t \coloneqq \bm{w}_i^t-\bm{w}^t = \bm{U}^{t\top}\big(\nabla f_i(\bm{x}^t)-\nabla f(\bm{x}^t)\big).\)
Since $\bm{U}^t$ has orthonormal columns, Assumption~\ref{ass:bounded_heterogeneity_basic} implies \(\frac{1}{n}\sum_{i=1}^n\|\bm{e}_i^t\|^2 \le \Delta^2.\)

\begin{lemma}[Frozen-estimator variance bound]
    \label{lem:heter_frozen_variance}
    Under Assumption~\ref{ass:bounded_heterogeneity_basic}, the frozen estimator is conditionally unbiased, and the following identities hold:
    \begin{align}
        \mathbb{E}\!\left[\widehat{\bm{w}}^t \,\middle|\, \bm{x}^t,\bm{U}^t\right]
        &=
        \bm{w}^t,
        \label{eq:unbiasedness}\\
        \mathbb{E}\!\left[\|\widehat{\bm{w}}^t\|^2 \,\middle|\, \bm{x}^t,\bm{U}^t\right]
        &=
        \frac{1}{n^2}\sum_{i=1}^n \frac{\|\bm{w}_i^t\|^2}{q_i},
        \label{eq:exact_second_moment}
    \end{align}
    Define the conditional variance
    $V^t\coloneqq\mathbb{E}[\|\widehat{\bm{w}}^t-\bm{w}^t\|^2\mid \bm{x}^t,\bm{U}^t]$.
    Then
    \begin{equation}
        V^t
        \le
        A_{\bm{q}}\|\bm{w}^t\|^2
        +
        \frac{2}{n^2}\sum_{i=1}^n\frac{\|\bm{e}_i^t\|^2}{q_i}.
        \label{eq:heter_frozen_variance}
    \end{equation}
    Consequently,
    \begin{equation}
        \mathbb{E}\!\left[V^t\,\middle|\,\bm{x}^t\right]
        \le
        \frac{r}{d}
        \left(
        A_{\bm{q}}\|\nabla f(\bm{x}^t)\|^2
        +
        \frac{2\Delta^2}{nq_{\min}}
        \right).
        \label{eq:expected_heter_frozen_variance}
    \end{equation}
\end{lemma}

\begin{proof}
    For every coordinate $k$, the marginal assignment law gives
    \[
        \mathbb{E}\!\left[
        (\widehat{\bm{w}}^t)_k
        \,\middle|\,\bm{x}^t,\bm{U}^t
        \right]
        =
        \sum_{i=1}^n q_i\frac{(\bm{w}_i^t)_k}{nq_i}
        =(\bm{w}^t)_k,
    \]
    which proves \eqref{eq:unbiasedness}.
    Moreover, since the squared norm is a sum of coordinate squares,
    \[
        \begin{aligned}
            \mathbb{E}\!\left[
            \|\widehat{\bm{w}}^t\|^2
            \,\middle|\,\bm{x}^t,\bm{U}^t
            \right]
            &= \sum_{k=1}^r\sum_{i=1}^n
            q_i\frac{((\bm{w}_i^t)_k)^2}{n^2q_i^2}\\
            &= \frac{1}{n^2}\sum_{i=1}^n
            \frac{\|\bm{w}_i^t\|^2}{q_i}.
        \end{aligned}
    \]
    Thus, no independence across direction assignments is required for \eqref{eq:exact_second_moment}.

    By \eqref{eq:exact_second_moment} and $V^t\le \mathbb{E}[\|\widehat{\bm{w}}^t\|^2\mid \bm{x}^t,\bm{U}^t]$,
    \[
        V^t
        \le
        \frac{1}{n^2}\sum_{i=1}^n\frac{\|\bm{w}_i^t\|^2}{q_i}
        =
        \frac{1}{n^2}\sum_{i=1}^n\frac{\|\bm{w}^t+\bm{e}_i^t\|^2}{q_i}.
    \]
    Using $\|\bm{a}+\bm{b}\|^2\le 2\|\bm{a}\|^2+2\|\bm{b}\|^2$ gives
    \[
        V^t
        \le
        A_{\bm{q}}\|\bm{w}^t\|^2
        +\frac{2}{n^2}\sum_{i=1}^n
        \frac{\|\bm{e}_i^t\|^2}{q_i}.
    \]
    This proves \eqref{eq:heter_frozen_variance}.
    Conditioning on $\bm{x}^t$ and applying Assumption~\ref{ass:isotropy_basic} gives
    \[
        \mathbb{E}\!\left[\|\bm{w}^t\|^2\,\middle|\,\bm{x}^t\right]
        =
        \frac{r}{d}\|\nabla f(\bm{x}^t)\|^2,
    \]
    and, with $\bm{g}_i^t\coloneqq \nabla f_i(\bm{x}^t)-\nabla f(\bm{x}^t)$,
    \[
        \mathbb{E}\!\left[
        \frac{2}{n^2}\sum_{i=1}^n\frac{\|\bm{e}_i^t\|^2}{q_i}
        \,\middle|\,\bm{x}^t\right]
        =
        \frac{r}{d}\frac{2}{n^2}\sum_{i=1}^n\frac{\|\bm{g}_i^t\|^2}{q_i}
        \le
        \frac{r}{d}\frac{2\Delta^2}{nq_{\min}}.
    \]
    This proves \eqref{eq:expected_heter_frozen_variance}.
\end{proof}

\subsection{Local Displacement and Accumulated Drift}

Because $\bm U^t$ has orthonormal columns, the coordinate parameterization in Section~\ref{sec:algodev} gives \(\|\bm{x}_i^{t,\ell}-\bm{x}^t\|=\|\bm{z}_i^{t,\ell}\|.\)
Thus, controlling $\|\bm{z}_i^{t,\ell}\|$ controls how far the local trajectory moves from the global point $\bm{x}^t$. The following lemma shows that this growth is driven by the current global projected gradient, client heterogeneity, and stochastic-gradient noise.

\begin{lemma}[Local coordinate growth]
    \label{lem:heter_local_growth}
    Suppose Assumptions~\ref{ass:smoothness_basic}, \ref{ass:unbiased_stochastic_local_oracle_basic}, \ref{ass:bounded_stochastic_projected_variance_basic}, and \ref{ass:bounded_heterogeneity_basic} hold, and assume \(\frac{L_fL\gamma}{nq_{\min}}\le 1.\)
    Then, for every client $i$ and inner step $\ell=0,\dots,L$,
    \begin{equation}
        \left( \mathbb{E}\!\left[\|\bm{z}_i^{t,\ell}\|^2\,\middle|\,\mathcal{H}_{t,0}\right] \right)^{1/2}
        \!\! \le\! \mathrm{e}\frac{\ell\gamma}{nq_i} \!\left(\!\|\bm{w}^t\| \!+\! \|\bm{e}_i^t\| \!+\! \sqrt{\frac{r}{d}}\,\nu_i \!\right)\!.
        \label{eq:heter_local_growth}
    \end{equation}
\end{lemma}
\begin{proof}
    By local smoothness and the definition $\bm{e}_i^t=\bm{w}_i^t-\bm{w}^t$,
    \[
        \begin{aligned}
            \|\bm{w}_i^{t,\ell}\|
            &\le
            \|\bm{w}_i^t\|
            +
            \|\bm{w}_i^{t,\ell}-\bm{w}_i^t\| \\
            &\le
            \|\bm{w}^t\|
            +
            \|\bm{e}_i^t\|
            +
            \|\bm{U}^{t\top}(\nabla f_i(\bm{x}_i^{t,\ell})-\nabla f_i(\bm{x}^t))\| \\
            &\le
            \|\bm{w}^t\|
            +
            \|\bm{e}_i^t\|
            +
            L_f\|\bm{x}_i^{t,\ell}-\bm{x}^t\| \\
            &=
            \|\bm{w}^t\|
            +
            \|\bm{e}_i^t\|
            +
            L_f\|\bm{z}_i^{t,\ell}\|,
        \end{aligned}
    \]
    where the last two steps use $\|\bm{U}^{t\top}\bm{v}\|\le \|\bm{v}\|$, the $L_f$-smoothness of $f_i$, and $\bm{x}_i^{t,\ell}-\bm{x}^t=\bm{U}^t\bm{z}_i^{t,\ell}$ with orthonormal columns in $\bm{U}^t$.
    Moreover,
    \[
        \widetilde{\bm{w}}_i^{t,\ell}
        =
        \bm{w}_i^{t,\ell}
        +
        (\widetilde{\bm{w}}_i^{t,\ell}-\bm{w}_i^{t,\ell}),
    \]
    and $\bm{w}_i^{t,\ell}$ is $\mathcal{H}_{t,\ell}$-measurable. Hence, by Minkowski's inequality in conditional $L_2$ and Assumption~\ref{ass:bounded_stochastic_projected_variance_basic},
    \[
        \begin{aligned}
            &\left(
            \mathbb{E}\!\left[\|\widetilde{\bm{w}}_i^{t,\ell}\|^2\,\middle|\,\mathcal{H}_{t,\ell}\right]
            \right)^{1/2}
            \\
            \le\;& \|\bm{w}_i^{t,\ell}\|
            + \left(
            \mathbb{E}\!\left[
            \|\widetilde{\bm{w}}_i^{t,\ell}-\bm{w}_i^{t,\ell}\|^2
            \,\middle|\,
            \mathcal{H}_{t,\ell}
            \right]
            \right)^{1/2} \\
            \le\;&
            \|\bm{w}^t\|
            +
            \|\bm{e}_i^t\|
            +
            L_f\|\bm{z}_i^{t,\ell}\|
            +
            \sqrt{r/d}\,\nu_i.
        \end{aligned}
    \]
    Let
    \[
        \begin{aligned}
            &s_{i,\ell}
            \coloneqq
            \left(
            \mathbb{E}\!\left[
            \|\bm{z}_i^{t,\ell}\|^2
            \,\middle|\,\mathcal{H}_{t,0}
            \right]
            \right)^{1/2}, \\
            &c_i^t
            \coloneqq
            \|\bm{w}^t\|+\|\bm{e}_i^t\|
            +\sqrt{r/d}\,\nu_i.
        \end{aligned}
    \]
    From \eqref{eq:vector_inner_update} and Minkowski's inequality in conditional $L_2$,
    \[
        \begin{aligned}
            s_{i,\ell+1}
            &=
            \left(
            \mathbb{E}\!\left[
            \left\|
            \bm{z}_i^{t,\ell}
            -
            \frac{\gamma}{nq_i}\bm{P}_i^t\widetilde{\bm{w}}_i^{t,\ell}
            \right\|^2
            \,\middle|\,
            \mathcal{H}_{t,0}
            \right]
            \right)^{1/2} \\
            &\le
            s_{i,\ell}
            +
            \frac{\gamma}{nq_i}
            \left(
            \mathbb{E}\!\left[
            \|\bm{P}_i^t\widetilde{\bm{w}}_i^{t,\ell}\|^2
            \,\middle|\,
            \mathcal{H}_{t,0}
            \right]
            \right)^{1/2}.
        \end{aligned}
    \]
    Since $\|\bm{P}_i^t\bm{v}\|\le\|\bm{v}\|$, the tower property and the preceding bound on $\widetilde{\bm{w}}_i^{t,\ell}$ imply
    \[
        \begin{aligned}
            &\left(
            \mathbb{E}\!\left[
            \|\bm{P}_i^t\widetilde{\bm{w}}_i^{t,\ell}\|^2
            \,\middle|\,
            \mathcal{H}_{t,0}
            \right]
            \right)^{\frac12}
            \\
            \le& \left(
            \mathbb{E}\!\left[
            \|\widetilde{\bm{w}}_i^{t,\ell}\|^2
            \,\middle|\,
            \mathcal{H}_{t,0}
            \right]
            \right)^{\frac12}
            = \left(
            \mathbb{E}\!\left[
            \mathbb{E}\!\left[
            \|\widetilde{\bm{w}}_i^{t,\ell}\|^2
            \,\middle|\,
            \mathcal{H}_{t,\ell}
            \right]
            \,\middle|\,
            \mathcal{H}_{t,0}
            \right]
            \right)^{\frac12} \\
            \le&
            \left(
            \mathbb{E}\!\left[
            (c_i^t+L_f\|\bm{z}_i^{t,\ell}\|)^2
            \,\middle|\,
            \mathcal{H}_{t,0}
            \right]
            \right)^{\frac12}
            \le
            c_i^t+L_fs_{i,\ell},
        \end{aligned}
    \]
    where the last step again uses Minkowski's inequality and the fact that $c_i^t$ is $\mathcal{H}_{t,0}$-measurable. Therefore,
    \[
        s_{i,\ell+1}
        \le
        \left(1+\frac{L_f\gamma}{nq_i}\right)s_{i,\ell}
        +
        \frac{\gamma}{nq_i}c_i^t.
    \]
    Since $s_{i,0}=0$, iterating this recursion gives
    \[
        s_{i,\ell}
        \le
        \frac{\gamma c_i^t}{nq_i}
        \sum_{m=0}^{\ell-1}
        \left(1+\frac{L_f\gamma}{nq_i}\right)^m.
    \]
    Using $1+a\le \exp(a)$ for $a\ge0$, we have
    \[
        \sum_{m=0}^{\ell-1}
        \left(1+\frac{L_f\gamma}{nq_i}\right)^m
        \le
        \sum_{m=0}^{\ell-1}
        \exp\!\left(\frac{L_fm\gamma}{nq_i}\right)
        \le
        \ell
        \exp\!\left(\frac{L_f\ell\gamma}{nq_i}\right).
    \]
    Therefore,
    \[
        s_{i,\ell}
        \le
        \frac{\ell\gamma c_i^t}{nq_i}
        \exp\!\left(\frac{L_f\ell\gamma}{nq_i}\right).
    \]
    The stepsize condition implies the exponential factor is at most $\mathrm{e}$ for $\ell\le L$. This proves \eqref{eq:heter_local_growth}.
\end{proof}

We next convert the local-displacement bound into a bound on the accumulated gradient drift in the global recursion.

\begin{lemma}[Local drift bound]
    \label{lem:heter_drift_bound}
    Under the assumptions of \Cref{lem:heter_local_growth},
    \begin{equation}
        \mathbb{E}\!\left[\|\bm{r}^t\|^2\,\middle|\,\bm{x}^t\right]
        \le
        \frac{r}{d}
        L^4\gamma^4
        \left(
        R_{\bm{q}}\|\nabla f(\bm{x}^t)\|^2
        +
        D_{\bm{q}}
        \right).
        \label{eq:heter_drift_bound}
    \end{equation}
\end{lemma}
\begin{proof}
    Fixing $\mathcal{H}_{t,0}$ and using \eqref{eq:drift_remainder}, Minkowski's inequality in $L_2$ gives
    \[
        \begin{aligned}
            &\left(
            \mathbb{E}\!\left[
            \|\bm{r}^t\|^2
            \,\middle|\,\mathcal{H}_{t,0}
            \right]
            \right)^{1/2}
            \\
            \le\,& \gamma\sum_{\ell=0}^{L-1}
            \sum_{i=1}^n \frac{1}{nq_i}
            \cdot
            \left(
            \mathbb{E}\!\left[
            \|\bm{P}_i^t(\bm{w}_i^{t,\ell}-\bm{w}_i^t)\|^2
            \,\middle|\,\mathcal{H}_{t,0}
            \right]
            \right)^{1/2}.
        \end{aligned}
    \]
    Since $\bm{U}^t$ has orthonormal columns,
    \[
        \begin{aligned}
            \|\bm{w}_i^{t,\ell}-\bm{w}_i^t\|
            &=
            \big\|\bm{U}^{t\top}
            \big(\nabla f_i(\bm{x}_i^{t,\ell})
            -\nabla f_i(\bm{x}^t)\big)\big\| \\
            &\le
            \|\nabla f_i(\bm{x}_i^{t,\ell})
            -\nabla f_i(\bm{x}^t)\|.
        \end{aligned}
    \]
    By Assumption~\ref{ass:smoothness_basic} and $\bm{x}_i^{t,\ell}-\bm{x}^t=\bm{U}^t\bm{z}_i^{t,\ell}$,
    \[
        \|\bm{w}_i^{t,\ell}-\bm{w}_i^t\|
        \le
        L_f\|\bm{x}_i^{t,\ell}-\bm{x}^t\|
        =
        L_f\|\bm{z}_i^{t,\ell}\|.
    \]
    Combining this with \eqref{eq:heter_local_growth}, Minkowski's inequality, and
    $\sum_{\ell=0}^{L-1}\ell\le L^2$ yields
    \[
        \begin{aligned}
            &\left(
            \mathbb{E}\!\left[
            \|\bm{r}^t\|^2
            \,\middle|\,\mathcal{H}_{t,0}
            \right]
            \right)^{\frac12}\\
            &\le
            \mathrm{e}L_fL^2\gamma^2
            \sum_{i=1}^n
            \frac{
            \|\bm{w}^t\|+\|\bm{e}_i^t\|
            +\sqrt{r/d}\,\nu_i
            }{n^2q_i^2}.
        \end{aligned}
    \]
    By Cauchy's inequality,
    \[
        \begin{aligned}
            &\left(
            \sum_{i=1}^n
            \frac{\|\bm{w}^t\|+\|\bm{e}_i^t\|+\sqrt{r/d}\,\nu_i}{n^2q_i^2}
            \right)^2
            \\
            =& \left(
            \sum_{i=1}^n
            \frac{1}{nq_i}
            \frac{\|\bm{w}^t\|+\|\bm{e}_i^t\|+\sqrt{r/d}\,\nu_i}{nq_i}
            \right)^2
            \\
            \le& \left(
            \frac{1}{n^2}\sum_{i=1}^n\frac{1}{q_i^2}
            \right)
            \left(
            \frac{1}{n^2}\sum_{i=1}^n
            \frac{1}{q_i^2}
            \big(
            \|\bm{w}^t\|+\|\bm{e}_i^t\|
            +\sqrt{r/d}\,\nu_i
            \big)^2
            \right).
        \end{aligned}
    \]
    Using $(a+b+c)^2\le 3(a^2+b^2+c^2)$ in the second factor gives
    \begin{align*}
        &\left(
        \sum_{i=1}^n
        \frac{\|\bm{w}^t\|+\|\bm{e}_i^t\|+\sqrt{r/d}\,\nu_i}{n^2q_i^2}
        \right)^2
        \\
        \le&
        \left(
        \frac{1}{n^2}\sum_{i=1}^n\frac{1}{q_i^2}
        \right)
        \Bigg[
        \frac{3}{n^2}\sum_{i=1}^n
        \frac{\|\bm{w}^t\|^2}{q_i^2}
        +\frac{3}{n^2}\sum_{i=1}^n
        \frac{\|\bm{e}_i^t\|^2}{q_i^2}
        +3\frac{r}{d}\nu_{\bm{q}}^2
        \Bigg].
    \end{align*}
    Conditioning on $\bm{x}^t$ and using Assumption~\ref{ass:isotropy_basic},
    \[
        \mathbb{E}\!\left[\|\bm{w}^t\|^2\,\middle|\,\bm{x}^t\right]
        =
        \frac{r}{d}\|\nabla f(\bm{x}^t)\|^2,
    \]
    and
    \[
        \begin{aligned}
            \mathbb{E}\!\left[
            \sum_{i=1}^n\frac{\|\bm{e}_i^t\|^2}{q_i^2}
            \,\middle|\, \bm{x}^t
            \right]
            &\le \frac{r}{d}\frac{1}{q_{\min}^2}
            \sum_{i=1}^n
            \|\nabla f_i(\bm{x}^t)-\nabla f(\bm{x}^t)\|^2
            \\
            &\le
            \frac{r}{d}\frac{n\Delta^2}{q_{\min}^2}.
        \end{aligned}
    \]
    Therefore, by the tower property, the preceding bound on
    $\mathbb{E}[\|\bm{r}^t\|^2\mid\mathcal{H}_{t,0}]$, and the last two displays,
    \[
        \begin{aligned}
            &\mathbb{E}\!\left[\|\bm{r}^t\|^2\,\middle|\,\bm{x}^t\right]
            \le \mathrm{e}^2L_f^2L^4\gamma^4
            \left(\frac{1}{n^2}\sum_{i=1}^n\frac{1}{q_i^2}\right)\times
            \\
            & \quad\Bigg[
            \frac{3}{n^2}\!\sum_{i=1}^n\frac{1}{q_i^2}\!
            \mathbb{E}\!\left[\|\bm{w}^t\|^2\,\middle|\,\bm{x}^t\right]
            \!+\! \frac{3}{n^2}\mathbb{E}\!\left[
            \sum_{i=1}^n\frac{\|\bm{e}_i^t\|^2}{q_i^2}
            \,\middle|\,\bm{x}^t\right]
            \!+\!\frac{3r}{d}\nu_{\bm{q}}^2\Bigg]
            \\
            &\le \frac{r}{d}L^4\gamma^4
            \Bigg[
            3\mathrm{e}^2L_f^2
            \left(\frac{1}{n^2}\sum_{i=1}^n\frac{1}{q_i^2}\right)^2
            \|\nabla f(\bm{x}^t)\|^2
            \\
            &\qquad\qquad\quad + \mathrm{e}^2L_f^2
            \left(\frac{1}{n^2}\sum_{i=1}^n\frac{1}{q_i^2}\right)
            \left(\frac{3\Delta^2}{nq_{\min}^2}+3\nu_{\bm{q}}^2\right)
            \Bigg]
            \\
            & =\frac{r}{d}L^4\gamma^4
            \left(R_{\bm{q}}\|\nabla f(\bm{x}^t)\|^2+D_{\bm{q}}\right),
        \end{aligned}
    \]
    which proves \eqref{eq:heter_drift_bound}.
\end{proof}

\subsection{Accumulated Stochastic Noise}
We finally bound the accumulated noise from fresh stochastic-gradient queries.

\begin{lemma}[Martingale-noise remainder bound]
    \label{lem:martingale_noise_bound}
    Under Assumptions~\ref{ass:unbiased_stochastic_local_oracle_basic} and \ref{ass:bounded_stochastic_projected_variance_basic},
    \begin{align}
        \mathbb{E}\!\left[\bm{\zeta}^t\,\middle|\,\bm{x}^t,\bm{U}^t\right]
        &=
        \bm{0},
        \label{eq:noise_zero_mean}\\
        \mathbb{E}\!\left[\|\bm{\zeta}^t\|^2\,\middle|\,\bm{x}^t,\bm{U}^t\right]
        &\le
        \frac{r}{d}L\gamma^2\nu_{\bm q}^2.
        \label{eq:noise_second_moment_bound}
    \end{align}
\end{lemma}
\begin{proof}
    By Assumption~\ref{ass:unbiased_stochastic_local_oracle_basic},
    \[
        \mathbb{E}\!\left[\bm{\zeta}^{t,\ell}\,\middle|\,\mathcal{H}_{t,\ell}\right]
        =
        \sum_{i=1}^n \frac{1}{nq_i}\bm{P}_i^t
        \mathbb{E}\!\left[\widetilde{\bm{w}}_i^{t,\ell}-\bm{w}_i^{t,\ell}\,\middle|\,\mathcal{H}_{t,\ell}\right]
        =
        \bm{0}.
    \]
    Hence, each $\bm{\zeta}^{t,\ell}$ is a martingale-difference increment from $\mathcal H_{t,\ell}$ to $\mathcal H_{t,\ell+1}$. In particular,
    \[
        \mathbb{E}\!\left[\bm{\zeta}^t\,\middle|\,\mathcal{H}_{t,0}\right]
        =
        \gamma\sum_{\ell=0}^{L-1}
        \mathbb{E}\!\left[\bm{\zeta}^{t,\ell}\,\middle|\,\mathcal{H}_{t,0}\right]
        =
        \bm{0},
    \]
    and taking expectation over the assignment yields \eqref{eq:noise_zero_mean}.

    For the second moment, if $\ell<m$, then $\bm{\zeta}^{t,\ell}$ is $\mathcal{H}_{t,m}$-measurable. Therefore,
    \[
        \begin{aligned}
            &\mathbb{E}\!\left[
            \langle \bm{\zeta}^{t,\ell},\bm{\zeta}^{t,m}\rangle
            \,\middle|\,\mathcal{H}_{t,0}
            \right]
            =
            \mathbb{E}\!\left[
            \mathbb{E}\!\left[
            \langle \bm{\zeta}^{t,\ell},\bm{\zeta}^{t,m}\rangle
            \,\middle|\,\mathcal{H}_{t,m}
            \right]
            \bigm|\,\mathcal{H}_{t,0}
            \right] \\
            &=
            \mathbb{E}\!\left[
            \left\langle
            \bm{\zeta}^{t,\ell},
            \mathbb{E}\!\left[
            \bm{\zeta}^{t,m}
            \,\middle|\,\mathcal{H}_{t,m}
            \right]
            \right\rangle
            \bigm|\,\mathcal{H}_{t,0}
            \right]
            =0.
        \end{aligned}
    \]
    Hence,
    \[
        \begin{aligned}
            &\mathbb{E}\!\left[\|\bm{\zeta}^t\|^2
            \,\middle|\,\mathcal{H}_{t,0}\right]
            =\gamma^2
            \mathbb{E}\!\left[
            \left\|\sum_{\ell=0}^{L-1}\bm{\zeta}^{t,\ell}\right\|^2
            \,\middle|\,\mathcal{H}_{t,0}\right]
            \\
            =\,& \gamma^2 \!\sum_{\ell=0}^{L-1}\! \mathbb{E}\!\left[ \|\bm{\zeta}^{t,\ell}\|^2 \,\middle|\,\mathcal{H}_{t,0} \right]
            \!+\! 2\gamma^2 \!\!\!\!\!\sum_{0\le \ell<m\le L-1}\!\!\!\!\!\mathbb{E}\!\left[ \langle \bm{\zeta}^{t,\ell},\bm{\zeta}^{t,m}\rangle \,\middle|\,\mathcal{H}_{t,0} \right]
            \\
            =\,& \gamma^2\sum_{\ell=0}^{L-1}
            \mathbb{E}\!\left[
            \|\bm{\zeta}^{t,\ell}\|^2
            \,\middle|\,\mathcal{H}_{t,0}
            \right],
        \end{aligned}
    \]
    where the last equality uses the vanishing cross terms shown above.
    Conditioned on $\mathcal{H}_{t,\ell}$, the projectors $\{\bm P_i^t\}_{i=1}^n$ have disjoint supports. Hence,
    \[
        \begin{aligned}
            \mathbb{E}\!\left[
            \|\bm{\zeta}^{t,\ell}\|^2
            \,\middle|\,\mathcal{H}_{t,\ell}
            \right]
            &=
            \sum_{i=1}^n\frac{1}{n^2q_i^2}
            \mathbb{E}\!\left[
            \|\bm{P}_i^t
            (\widetilde{\bm{w}}_i^{t,\ell}-\bm{w}_i^{t,\ell})\|^2
            \,\middle|\,\mathcal{H}_{t,\ell}
            \right]\\
            &\le
            \frac{r}{d}\nu_{\bm{q}}^2.
        \end{aligned}
    \]
    Applying the tower property to each inner step and summing the $L$ conditional second-moment bounds proves \eqref{eq:noise_second_moment_bound}.
\end{proof}

\subsection{One-Step Descent and Completion of the Proof}
The next proposition expresses one-round progress in terms of the frozen-estimator variance, local drift, and stochastic noise. We then substitute their bounds to obtain the claimed convergence guarantee.

\begin{proposition}[One-step descent inequality]
    Under Assumption~\ref{ass:smoothness_basic} and the conditions of \Cref{lem:heter_frozen_variance,lem:martingale_noise_bound}, the iterates generated by \eqref{eq:global_recursion_frozen} satisfy
    \begin{align}
        &\mathbb{E}\!\left[ f(\bm{x}^{t+1}) \,\middle|\,\bm{x}^t,\bm U^t \right] \nonumber\\
        &\le f(\bm{x}^t) - \left(\frac{3\eta L\gamma}{4} - L_f\eta^2L^2\gamma^2\right) \|\bm w^t\|^2
        \nonumber\\
        &\quad + L_f\eta^2L^2\gamma^2V^t
        + \left(\frac{\eta}{L\gamma}+2L_f\eta^2\right) \mathbb{E}\!\left[ \|\bm r^t\|^2 \,\middle|\,\bm{x}^t,\bm U^t \right]\nonumber\\
        &\quad+ 2L_f\eta^2 \mathbb{E}\!\left[ \|\bm\zeta^t\|^2 \,\middle|\,\bm{x}^t,\bm U^t \right].
        \label{eq:one_step}
    \end{align}
\end{proposition}

\begin{proof}
    By smoothness, the orthonormality of $\bm U^t$, and \eqref{eq:global_recursion_frozen},
    \[
        \begin{aligned}
            f(\bm{x}^{t+1})
            \le{}&f(\bm{x}^t)
            -\eta\left\langle
            \bm w^t,L\gamma\widehat{\bm w}^t+\bm r^t+\bm\zeta^t
            \right\rangle\\
            &+\frac{L_f\eta^2}{2}
            \left\|L\gamma\widehat{\bm w}^t+\bm r^t+\bm\zeta^t\right\|^2.
        \end{aligned}
    \]
    Young's inequality and the squared-norm inequality give
    \[
        \begin{aligned}
            -\eta\langle\bm w^t,\bm r^t\rangle
            &\le\frac{\eta L\gamma}{4}\|\bm w^t\|^2
            +\frac{\eta}{L\gamma}\|\bm r^t\|^2,\\
            \left\|L\gamma\widehat{\bm w}^t+\bm r^t+\bm\zeta^t\right\|^2
            &\le 2L^2\gamma^2\|\widehat{\bm w}^t\|^2
            +4\|\bm r^t\|^2+4\|\bm\zeta^t\|^2.
        \end{aligned}
    \]
    Taking conditional expectation, using \eqref{eq:unbiasedness}, \eqref{eq:noise_zero_mean}, and
    $\mathbb{E}[\|\widehat{\bm w}^t\|^2\mid\bm{x}^t,\bm U^t]=\|\bm w^t\|^2+V^t$, and collecting terms yields \eqref{eq:one_step}.
\end{proof}

\begin{proof}[Completion of the proof of Theorem~\ref{thm:heter_nonconvex_plus}]
    Taking total expectation in \eqref{eq:one_step} and applying \eqref{eq:expected_heter_frozen_variance}, \eqref{eq:heter_drift_bound}, \eqref{eq:noise_second_moment_bound}, and \Cref{prop:subspace_full_gradient_basic}, we obtain the following coefficient of $\mathbb E\|\nabla f(\bm x^t)\|^2$ on the descent side after factoring out the common $r/d$ projection factor:
    \[
        \eta L\gamma
        \left[
        \frac34-L_f\eta L\gamma(1+A_{\bm q})
        -L^2\gamma^2R_{\bm q}(1+2L_f\eta L\gamma)
        \right].
    \]
    This is at least $\eta L\gamma/2$ by \eqref{eq:heter_stepsize_condition}. Therefore,
    \begin{align}
        & \mathbb{E}[f(\bm{x}^{t+1})]
        \nonumber\\
        \le\;& \mathbb{E}[f(\bm{x}^t)]
        - \frac{\eta L\gamma r}{2d}
        \mathbb{E}\|\nabla f(\bm{x}^t)\|^2
        + \frac{r}{d} \Bigg[ \frac{2L_f\eta^2L^2\gamma^2\Delta^2}{nq_{\min}}
        \nonumber\\
        &\quad + 2L_f\eta^2L\gamma^2\nu_{\bm q}^2
        + \eta L^3\gamma^3 \left(1+2L_f\eta L\gamma\right)D_{\bm q}
        \Bigg].
        \label{eq:heter_main_descent}
    \end{align}
    Summing \eqref{eq:heter_main_descent} over $t=0,\dots,T-1$, applying Assumption~\ref{ass:lower_bounded_objective_basic}, and dividing by $T\eta L\gamma r/(2d)$ yields \eqref{eq:heter_avg_bound}.
\end{proof}